\documentclass[twoside,11pt]{article}

\usepackage{blindtext}
\usepackage[preprint]{jmlr2e}
\newtheorem{assumption}[theorem]{Assumption}

\usepackage[utf8]{inputenc}
\usepackage[T1]{fontenc}
\usepackage{booktabs}
\usepackage{multirow}
\usepackage{amsfonts}
\usepackage{nicefrac}
\usepackage{microtype}
\usepackage{xcolor}
\usepackage{amsmath}
\usepackage{mathtools}
\usepackage{thmtools}
\usepackage{thm-restate}
\usepackage[format=hang,labelsep=colon]{caption}  
\usepackage{subcaption}
\usepackage[ruled, vlined, linesnumbered]{algorithm2e}

\newcommand{\MLC}{MLC}
\newcommand{\FHS}{FHS}
\newcommand{\vtheta}{\boldsymbol{\theta}}
\newcommand{\vmu}{\boldsymbol{\mu}}
\newcommand{\vsigma}{\boldsymbol{\sigma}}
\newcommand{\vdelta}{\boldsymbol{\delta}}
\newcommand{\vx}{\mathbf{x}}

\hypersetup{hidelinks}

\usepackage{lastpage}
\jmlrheading{XX}{2026}{1-\pageref{LastPage}}{MM/YY; Revised MM/YY}{MM/YY}{YY-NNNN}{Giulia Foroni, Olivier Humbert, and Marco Lorenzi}

\ShortHeadings{Sequentially Verified Prior Elicitation}{Foroni, Humbert, and Lorenzi}
\firstpageno{1}

\begin{document}

\title{SVIPE: Sequentially Verified Prior Elicitation for Guaranteed Knowledge-Driven Bayesian Inference}

\author{\name Giulia Foroni \email giulia.foroni@inria.fr \\
       \addr EPIONE team\\
       Universit\'e C\^ote d'Azur, INRIA center of Universit\'e C\^ote d'Azur,\\
       AI cluster 3IA C\^ote d'Azur, Institut de Biologie Valrose (IBV)\\
       Department of Nuclear Medicine, Centre Antoine Lacassagne\\
       2004 route des Lucioles BP 93, 06902 Sophia Antipolis Cedex, France
       \AND
       \name Olivier Humbert \email olivier.humbert@univ-cotedazur.fr \\
       \addr Universit\'e C\^ote d'Azur, INSERM, CNRS, Institut de Biologie Valrose (IBV)\\
       Department of Nuclear Medicine, Centre Antoine Lacassagne\\
       28, avenue de Valombrose, 06107 Nice Cedex 2, France
       \AND
       \name Marco Lorenzi \email marco.lorenzi@inria.fr \\
       \addr EPIONE team\\
       INRIA center of Universit\'e C\^ote d'Azur, AI cluster 3IA C\^ote d'Azur\\
       2004 route des Lucioles BP 93, 06902 Sophia Antipolis Cedex, France}
       \editor{Name of the Action Editor}

\maketitle

\begin{abstract}
Prior elicitation from large language models (LLMs) offers a scalable alternative to expert-driven Bayesian workflow, but no existing framework offers formal guarantees that elicited knowledge will not degrade downstream Bayesian inference. We introduce Sequentially Verified Prior Elicitation (SVIPE), an agentic framework in which a Querying Agent, an Expert Agent, and a Verifier Agent interact in a closed loop: each knowledge claim generated by the Expert Agent must pass a calibrated evidence threshold enforced by the Verifier before it can update the prior distribution.
We prove that SVIPE terminates in finite steps, monotonically improves the elicitation objective, and yields a prior that provably reduces labeled sample complexity relative to an uninformative baseline, while ensuring robustness to erroneous inputs. Experiments on real-world survival analysis benchmarks in oncology and cardiovascular disease confirm these theoretical properties and demonstrate consistent gains over unverified elicitation baselines, particularly in the low-data regime where prior quality most directly governs posterior behavior. SVIPE provides the first formal framework for knowledge-driven Bayesian inference with reliability guarantees.
\end{abstract}

\begin{keywords}
  prior elicitation, Bayesian survival analysis, calibrated verification, multi-agent systems, large language models 
\end{keywords}

\section{Introduction}
\label{sec:intro}
Prior elicitation is the process of constructing a prior distribution in Bayesian statistics based on expert knowledge, literature findings, or domain assumptions \cite{mikkola2024, ohagan2006, kadane1998}. In critical application domains, such as in healthcare, elicited priors have been shown to regularize inference, guide parameter estimation, and enhance generalization, especially in typical settings with limited or noisy data \cite{spiegelhalter2004}.\\
\\
Originally developed to formalize and encode domain-expert judgement in the form of probability distributions over quantities of interest (e.g., as implemented in structured elicitation frameworks such as SHELF \cite{gosling2017shelf}), prior elicitation has recently attracted renewed attention in light of efforts to automate the extraction of probabilistic knowledge from large language models (LLMs) \cite{capstick2024}. LLMs offer today an unprecedented opportunity to reduce the reliance on expert availability and to improve the consistency across elicitation tasks. 
Nevertheless, current approaches to automated prior elicitation typically assume that the elicited information is accurate and can be seamlessly incorporated into Bayesian models for downstream inference. Systematic verification of prior quality and reliability is generally neglected and is not treated as an explicit component of the elicitation pipeline. 
The reliance on LLMs for prior elicitation thus introduces novel risks and technical challenges. In particular, LLM-derived priors may be affected by hallucinations, fail to reflect the specific application context, and suffer from limited transparency and explainability \cite{ji2023}. Moreover, the knowledge encoded in LLMs may reflect incomplete, biased, or outdated training data, potentially propagating systematic errors into the elicited distributions. Consequently, such priors may lack trustworthiness and could lead to harmful outcomes, especially in sensitive downstream settings, such as in healthcare applications.\\
Existing prior elicitation frameworks provide no guarantee that expert knowledge, once encoded as a prior, will not harm downstream inference.
In this work, we address this issue with \textbf{Sequentially Verified Prior Elicitation (SVIPE)}, an agentic protocol in which a Querying Agent elicits structured knowledge claims from an Expert Agent, and an independent Verifier Agent (which can be automated or on a human-in-the-loop) filters each claim against a calibrated evidence threshold before it enters the prior. The resulting verified prior elicitation framework provides the first formal guarantees for knowledge-driven Bayesian inference: finite termination of the elicitation loop, soundness of the resulting prior under a tight Verifier calibration threshold, and reduction in labeled sample complexity relative to an uninformative baseline.\\
\\
Our framework is experimentally validated in two real-world clinical applications in the context of  survival analysis for cancer and cardiovascular disease. In all these cases, the theoretical properties of SVIPE are empirically demonstrated, showing the concrete benefits of the verified elicitation loop in concrete sensitive tasks.
To summarize, this paper makes the following key contributions:
\begin{itemize}
    \item \textbf{Multi-Agent Prior Elicitation Protocol}: We reformulate prior elicitation under an agentic protocol, in which elicitation is the result of the interaction between Querying Agent, Expert Agent and Verifier Agent.
    
    \item \textbf{Formal Guarantees for Knowledge-Driven Bayesian Inference}: We establish formal guarantees for our framework: finite loop termination, monotonic objective improvement, and sample efficiency. Experimentally, we demonstrate a better generalization, especially in the small sample size regime.
    \item \textbf{Application to Real-world Clinical Problems}: We validate our framework in the survival analysis task in cancer and cardiovascular disease.
\end{itemize}
\section{Related Work}
\label{sec:related}
Prior elicitation is a foundational component of Bayesian inference with a long history of structured methodology \cite{ohagan2006, mikkola2024}. The Sheffield Elicitation Framework (SHELF) \cite{gosling2017shelf} provides protocols for translating expert beliefs into probability distributions via quantile-based interviews, while \citet{soares2024recommendations} discusses potential bottlenecks that limit the reliability of elicited priors. Aggregating multiple experts through pooling \cite{cooke1991} or consensus \cite{kadane1998} introduces further challenges: mathematical pooling may obscure individual uncertainty, and consensus is costly to scale.
The use of large language models for automated prior elicitation has recently attracted attention \cite{capstick2024}. LLMs can approximate domain expertise and generate probabilistic outputs at scale, but their outputs are susceptible to hallucination, miscalibrated confidence, and outdated training data \cite{ji2023}. Mitigation strategies include retrieval-augmented generation, self-consistency checking and constitutional feedback \cite{lewis2020rag,wang2023selfconsistency,bai2022constitutional}, but none of these provide formal guarantees on the quality of the resulting prior distributions for downstream Bayesian inference.
Robustness of Bayesian updating under misspecified or unreliable evidence has motivated adaptive \cite{grunwald2012safe} and coarsened posteriors \cite{miller2019robust}, which attenuate the influence of individual evidence through a scalar weight (analogous to the credibility weight $\gamma_t$ adopted in our work). 
Unlike these approaches, SVIPE applies weighting at the level of individual knowledge claims rather than observations, and derives the required weight from a calibrated Verifier threshold $\gamma_t$ with formal soundness guarantees.
Sequential query selection for maximising information about model parameters has been studied in Bayesian experimental design \cite{chaloner1995} and Bayesian active learning \cite{houlsby2011bald}, both of which use expected information gain as a query criterion. The product-of-experts framework \cite{hinton2002} provides the update rule we adopt, while related continual learning methods \cite{parisi2019continual} address sequential knowledge accumulation but without verification or termination guarantees. SVIPE is the first framework to combine structured claim-level verification, formal soundness, finite termination, and quantified sample complexity reduction in a unified agentic protocol.
\section{Methods}
\label{sec:method}
\begin{figure}[t]
    \centering
    \includegraphics[width=\linewidth]{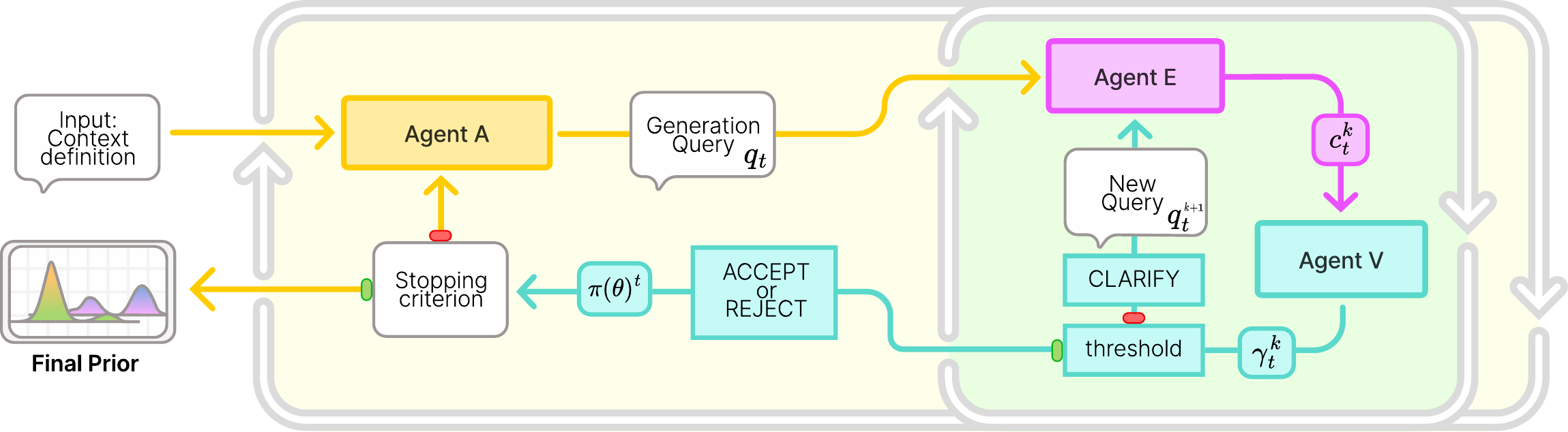}
    \caption{Overview of the SVIPE framework. The architecture consists of three interacting agents: a Querying agent (A), an Expert agent (E), and a Verifier agent (V). The outer loop models the iterative elicitation process, where A generates queries, E retrieves domain knowledge, and V evaluates and incorporates verified information into the prior. The inner loop captures the refinement phase between E and V, where claims are iteratively clarified and validated until a reliability threshold is met. This nested interaction progressively constructs an informative and verified prior distribution.}
    \label{fig:framework}
\end{figure}
We introduce here Sequentially Verified Prior Elicitation (SVIPE), an agentic architecture designed to elicit informative priors with formal guarantees for knowledge-driven Bayesian inference.\\
\\
Let $\mathbf{X} = (X_1, \dots, X_p) \in \mathcal{X} \subseteq \mathbb{R}^p$ denote the observed data,  $Y \in \mathcal{Y}$ the target space, $\mathcal{F} = \{f_{\vtheta}: \mathcal{X} \rightarrow \mathcal{Y} | \vtheta \in \Theta\}$ the model class and let $\vtheta \in \Theta$ represent the model parameters. In a Bayesian setting, inference proceeds by combining prior knowledge with observed data to compute the posterior distribution $p(\vtheta \mid \mathbf{X}) \propto p(\mathbf{X} \mid \vtheta)\, p(\vtheta)$,
where $p(\vtheta)$ denotes the prior distribution.\\
\\
SVIPE is based on the interaction of three agents:\\
\\
\textbf{Querying agent (A).} Aims at eliciting the expert to update the prior with relevant information.\\
\\
\textbf{Expert agent (E).} Retrieves knowledge from the domain $\mathcal{D}$ in response to the queries.\\
\\
\textbf{Verifier agent (V).} Evaluates the reliability and consistency of the extracted knowledge.\\
\\
As illustrated in Figure~\ref{fig:framework}, the framework operates as an iterative dialogue among the agents, progressively refining the prior distribution. The interaction is structured through two nested loops: the \textbf{Outer Loop} describes the interactions between agents \textbf{A}, \textbf{E} and \textbf{V} in updating the prior at each elicitation round; the \textbf{Inner Loop} describes the interaction between \textbf{E} and \textbf{V} in refining the elicited knowledge and establishing the reliability of the elicited information to be injected in the prior.

\subsection{Outer loop}\label{sec:outer} 
The Querying agent is defined as the tuple $A = \langle \pi^{(t)}, Q_A, \mathcal{F}_t \rangle$,
where $\pi^{(t)}$ denotes the current prior distribution over $\Theta$, $Q_A$ is the query generation mechanism, and $\mathcal{F}_t$ is the filtration generated by all events up to and including round $t$.
At each iteration, the query agent generates a query $q_{t+1} \sim Q_A(q \mid \pi^{(t)}, \mathcal{F}_t)$ aimed at eliciting informative knowledge about $\vtheta$.
The query $q_{t+1}$ is then passed to the Expert agent $E$, defined as $
    E = \langle \mathcal{D}_E, R_E \rangle
$, where $\mathcal{D}_E$ denotes the agent’s knowledge base, and $R_E : \mathcal{Q} \rightarrow \mathcal{D}_E$ is a response function mapping queries to structured knowledge units.
Upon a query request, the Expert produces a claim $c_{t+1} = R_E(q_{t+1})$, sampled from the space of admissible claims.
After obtaining the claim $c_{t+1}$ and associated auxiliary information from the Expert agent $E$, the Verifier agent $V$ is responsible for assessing the reliability of the elicited knowledge by assigning a confidence weight $\gamma_{t+1} \in [0,1]$. Based on this evaluation, the 
Verifier agent produces an outcome $V_{t+1}$:\\
\\
\underline{$V_{t+1} = \textbf{ACCEPT}$}. The claim is accepted with an effective weight $\gamma_{t+1}$, and the 
prior is updated via the product of experts
\begin{equation}
\label{eq:updating_formula}
    \pi^{(t+1)}(\vtheta) \propto \pi^{(t)}(\vtheta) \cdot \phi_{c_{t+1}}(\vtheta)^{\gamma_{t+1}},
\end{equation}
where $\phi_{c_{t+1}}(\vtheta)$ is any non-negative measurable function of $\vtheta$ with finite normalising constant induced by the claim $c_{t+1}$. For example, $\phi_{c_{t+1}}(\vtheta)$ can take the form of parametric density (e.g. Gaussian likelihood), interval indicators, sigmoid/logit functions, exponential family or moment constraints.\\
\\
\underline{$V_{t+1} = \textbf{REJECT}$}. The claim is discarded, and its weight is set to zero, i.e., $\gamma_{t+1} = 0$, leading to $\pi^{(t+1)}(\vtheta) = \pi^{(t)}(\vtheta)$.\\
\\
\underline{$V_{t+1} = \textbf{CLARIFY}$}. the claim is considered insufficiently reliable for acceptance, yet not erroneous enough to be rejected. In this case, the Verifier requests additional clarification from the expert agent, initiating the Inner Loop.\\
\\
When a claim is accepted, the Verifier updates the prior distribution and passes it back to the Querying agent, which updates $\mathcal{K}_A^{(t+1)}$, the set of claims accepted by the end of round $t+1$, and initiates the next iteration. $\mathcal{F}_{t+1}$ is updated under the filtration loop: $\mathcal{F}_{t+1} = \sigma( (c_1, V_1), (c_2, V_2), \ldots, (c_{t+1},V_{t+1}))$.

\subsection{Inner loop}\label{sec:inner} 
The scope of the Inner Loop is to produce a sequence of progressively refined claims $\{c_t^{(k)}\}_{k=0}^{k_{\max}}$, where at each inner iteration $k$ the claim is updated with newly extracted information, 
    $c_t^{(k+1)} = c_t^{(k)} \oplus c_{t,k}^{\text{update}}$. 
Depending on the structure of the claims, the $\oplus$ operator may correspond to merging independent estimates (e.g., pooling sample sizes), tightening uncertainty bounds (e.g., intersecting confidence intervals), or reconciling multiple statements into a consensus representation. In parallel, the Verifier maintains a dynamic confidence score $\gamma_t^{(k)}$ associated with the current claim $c_t^{(k)}$.
In particular, let $\gamma_t^{(0)}$ be the initial confidence for claim $c_t$. At each
inner iteration $k\ge 0$, an evidence retrieval mechanism returns an
evidence unit $e_{t,k}$ and the Verifier updates the confidence score via
$  \gamma_t^{(k+1)} \;=\; \Pi_{[0,1]}\!\left(\gamma_t^{(k)} + \xi_{t,k}\right)$, 
where $\xi_{t,k}\in\mathbb{R}$ is the confidence increment induced by
$e_{t,k}$, and $\Pi_{[0,1]}$ denotes projection onto $[0,1]$. The inner loop terminates at the stopping time
\begin{equation*}
  k_{\mathrm{stop}}
  \;\overset{\triangle}{=}\;
  \inf\left\{
    k\ge 0:
    \gamma_t^{(k)} \ge \gamma_{\min}
    \;\;\text{or}\;\;
    k \ge k_{\max}
  \right\}.
  \label{eq:k_stop_def}
\end{equation*}
At termination, the verdict is defined as $V_t = \textsc{Accept}$, when $\gamma_t^{(k_{\mathrm{stop}})} \ge \gamma_{\min}$, or $V_t = \textsc{Reject}$ otherwise.

\section{Theoretical analysis}
\label{sec:theory}
Let $\mathcal{R}_{\vtheta} = \mathbb{E}_{(\mathbf{X},Y)}\left[ L(f_{\vtheta}(\mathbf{X}),Y)\right]$ be the expected loss, and let $\mathcal{R}(\pi) = \mathbb{E}_{\hat{\vtheta}\sim\pi}\mathcal{R}_{\hat{\vtheta}}$ be the \textbf{Bayesian Risk} under prior $\pi$. Let $\vmu^{(t)} = \mathbb{E}_{\pi^{(t)}}[\vtheta]$ denote the mean of the prior distribution at the SVIPE iteration step $t$ and $\mathcal{R}_{\vmu}$ be the expected loss computed at the prior mean, which we refer to as \textbf{Mean Risk}. Finally, we denote the change in Mean Risk as $\Delta \mathcal{R}_{\vmu} = \mathcal{R}_{\vmu^{(t+1)}} - \mathcal{R}_{\vmu}$.\\
\\
In the following section, we illustrate and discuss the theoretical properties of SVIPE. Complete proofs and discussions are available in  Appendix \ref{sec:proofs}. 
Our analysis starts under the assumption of a strictly convex loss and it establishes that the SVIPE protocol is \emph{sound}, in the sense that it does not increase
expected risk when the Verifier is sufficiently accurate with respect to a given critical threshold. Under this setting, we first derive a soundness condition (Theorem~\ref{theo:mean_soundness}) showing that each
elicitation step improves the Mean Risk in expectation. This theory can be extended under a milder assumption on the loss by adopting an alternative definition of correctness based on Bayesian Risk (Theorem \ref{theo:soundness}). We then compare in detail the two notions of soundness and discuss their implications. We also provide a closed-form approximation of the SVIPE critical threshold under a Gaussian prior and Gaussian constraint update, yielding explicit expressions for squared error and Cox survival objectives (Appendix \ref{app:derivation_gamma}).\\
Next we link sample efficiency to Mean Risk gain, showing that
the SVIPE prior reduces the number of labelled samples required to reach
any fixed risk target.\\
We then prove that both the outer elicitation loop and the inner
evidence-gathering loop terminate under mild assumptions, including
a finite evidence availability and information gain decay.\\
Finally, we demonstrate the variance reduction property of SVIPE, which guarantees a decrease in predictive uncertainty at every iteration.

\subsection{Soundness for Mean Risk}\label{sec:soundness} 
\begin{definition}[Mean Correctness]\label{def:mean_correctness}
A claim $c_t$ is \emph{correct} if and only if $\Delta \mathcal{R}_{\vmu} \leq 0$.\end{definition}
Under this definition, a claim qualifies as correct exactly when incorporating it into the prior leads to a non-increase in the Mean Risk, i.e., when integrating the claim $c_t$ moves the point estimate $\vmu^{(t)}$
toward lower-risk regions of $\Theta$.
\begin{assumption}[Calibrated mean credibility] \label{assuption:mean_calibr_cred}    Let $A_t^{\mu}$ be the event that the claim $c_t$ is correct as per Definition \ref{def:mean_correctness}, then $p(A_t^{\mu} | V_t = \textrm{Accept}) = \gamma_t \geq \gamma_{min}\geq \gamma_t^{\mu, *}$.\end{assumption}
This assumption states the Verifier is calibrated, i.e. that its accuracy is, in expectation, above a certain threshold $\gamma_t^{\mu,*}$. In Appendix~\ref{app:derivation_gamma}, we provide an explicit derivation of the critical threshold $\gamma_t^{\mu,*}$ under Gaussian prior and Gaussian constraints, where it can be shown that $\gamma_t^{\mu,*}=\frac{1}{2}$.
\begin{restatable}[Mean soundness]{theorem}{MeanSoundness}
\label{theo:mean_soundness}    
Under Assumption \ref{assuption:mean_calibr_cred} and with $\gamma_{min}\geq\gamma_t^{\mu,*}$ for all $t$, the SVIPE protocol produces mean estimates $\{\vmu^{(t)}\}$ satisfying:
\begin{eqnarray}        
\mathbb{E}_{\mathcal{V}}\left[\mathcal{R}_{\vmu^{(t+1)}}\right]\leq \mathbb{E}_{\mathcal{V}}\left[\mathcal{R}_{\vmu^{(t)}}\right] \leq \ldots \leq \mathbb{E}_{\mathcal{V}}\left[\mathcal{R}_{\vmu^{(0)}}\right] = \mathcal{R}_{\vmu^{(0)}}.
\end{eqnarray}
Where the expectation $\mathbb{E}_{\mathcal{V}}$ is over the Verifier's stochastic decisions over the randomness of the elicitation trajectory $\mathcal{F}_t$ across $t$ rounds.
\end{restatable}
Theorem~\ref{theo:mean_soundness} implies that integrating correct claims improves the expected Mean Risk at every iteration.

\subsection{Soundness for Bayesian Risk}
This section presents a new version of Theorem~\ref{theo:mean_soundness}, built around an alternative definition of correctness. The full proof of the new formulation of the soundness theorem is presented in Appendix \ref{app:proof soundness}. Finally, the section concludes with a comparison between the two notions of correctness.\\
Firstly, let us introduce an alternative definition of correctness.
 \begin{definition}[Covariance Correctness]\label{def:correctness} A claim $c_t$ is \emph{correct} if and only if
 \begin{equation*}
     {Cov}_{\pi^{(t-1)}}\left(\phi_{c_t}^{\gamma_t}, \mathcal{R}_{\vtheta} \right)\leq 0.
 \end{equation*}
\end{definition}
Definition \ref{def:correctness} implies that a correct claim increases the weight of low risk regions of $\Theta$ (minimizing $\mathcal{R}_{\vtheta}$). Equivalently, the claim is incorrect when the covariance is positive, and thus the constraint $\phi_c^t$ pushes the prior away from a minimizer of $\mathcal{R}_{\vtheta}$.\\
Under Assumption \ref{assuption:mean_calibr_cred}, and for a new calibration threshold $\gamma^*$, we can formulate an extension of the soundness theorem.
\begin{restatable}[Covariance soundness]{theorem}{CovarianceSoundness}
\label{theo:soundness}
    Under the assumption that $\gamma_t \geq \gamma_{min}\geq\gamma^*$, the SVIPE protocol produces priors $\{\pi^{(t)}\}$ satisfying:
\begin{eqnarray}
        \mathbb{E}_{\mathcal{V}}\left[\mathcal{R}(\pi^{(t+1)})\right]\leq \mathbb{E}_{\mathcal{V}}\left[\mathcal{R}(\pi^{(t)})\right] \leq \ldots \leq \mathbb{E}_{\mathcal{V}}\left[\mathcal{R}(\pi^{(0)}\right] = \mathcal{R}(\pi^{(0)}).
        \end{eqnarray}
where the expectation $\mathbb{E}_{\mathcal{V}}$ is over the Verifier's stochastic  decisions across the randomness of the elicitation trajectory $\mathcal{F}_t$ across $t$ rounds.
\end{restatable}
Theorem \ref{theo:soundness} implies that integrating correct claims improves the expected loss at every iteration.

\subsection{Comparison of correctness definitions}
\label{app:compare_def_correct}
In this section, we investigate the two notions of correctness to better understand their differences. Under Definition \ref{def:mean_correctness}, the qualification of claim correctness has a direct geometric reading: the point estimate $\vmu^{(t)}$ is only updated in directions that do not raise $\mathcal{R}_{\mu}$. Under Definition \ref{def:correctness}, instead, we can define as \emph{correct} those claims that increases the weight of low risk (minimizing $\mathcal{R}_{\vtheta}$) regions of $\Theta$.\\
In what follows, our analysis is based on the Gaussian case associated with Assumption \ref{ass:gaussian}. This case is motivated and satisfied by our experimental setup (Section \ref{sec:experiments} and Appendix \ref{app:implementation_survival}).
\begin{assumption}[Univariate Gaussian updates]
\label{ass:gaussian}
The initial prior is a product of independent univariate Gaussians,
\[
  \pi^{(0)}(\vtheta) = \prod_{j=1}^{p} \mathcal{N}\big(\, \mu^{(0)}_j, \sigma^{2\,(0)}_{ii}\big),
  \qquad \text{i.e.}\quad
  \Sigma^{(0)} = \operatorname{diag}\big(\sigma^{2\,(0)}_{11}, \dots, \sigma^{2\,(0)}_{pp}\big) \succ 0 .
\]
At round $t$, an accepted claim $c_{t}$ acts on a single coordinate $i \in \{1,\dots,p\}$ through the univariate Gaussian constraint
\[
  \phi^{\gamma_{t}}_{c_{t}}(\vtheta)
  = \exp\!\left( -\frac{\big(\bold{e}_i^T\vtheta - \mu_{c_{t}}\big)^2}{2\tilde{\tau}^2_{t}} \right),
  \qquad
  \tilde{\tau}^2_{t} = \frac{\tau^2_{c_{t}}}{\gamma_{t}},
\]
where $\mu_{c_{t}} \in \mathbb{R}$ is the centre of the claim, $\tau^2_{c_{t}} \in (0,\infty)$ its stated variance, and $\gamma_{t} \in (0,1]$ the Verifier's credibility weight.
\end{assumption}
Under Assumptions~\ref{ass:gaussian}, the precision update~\eqref{eq:Sigma_update} adds the diagonal term $\tilde{\tau}^{-2}_{t+1} \bold{e}_i \bold{e}_i^{\top}$, so by induction $\pi^{(t)} = \mathcal{N}\big(\vmu^{(t)}, \Sigma^{(t)}\big)$ with $\Sigma^{(t)}$ diagonal for every $t \geq 0$. In particular, $\pi^{(t)}$ is symmetric about $\vmu^{(t)}$, and an update on coordinate $i$, reduces exactly to the univariate form (Equations~\eqref{eq:Sigma_update}-\eqref{eq:Mu_update},  Appendix \ref{app:gaussian_update}), while leaving all other components unchanged:
\[
  \sigma^{2\,(t+1)}_{ii} = \frac{\sigma^{2\,(t)}_{ii}\, \tilde{\tau}^2_{t+1}}{\sigma^{2\,(t)}_{ii} + \tilde{\tau}^2_{t+1}},
  \qquad
  \Delta\mu_i = \frac{\sigma^{2\,(t)}_{ii}\big(\mu_{c_{t+1}} - \mu^{(t)}_i\big)}{\sigma^{2\,(t)}_{ii} + \tilde{\tau}^2_{t+1}} .
\]
\[
  \mu^{(t+1)}_j = \mu^{(t)}_j, \qquad
  \sigma^{2\,(t+1)}_{jj} = \sigma^{2\,(t)}_{jj}, \qquad \forall\, j \neq i .
\]
We also rely on the following assumption:
\begin{assumption}[Smoothness and strict convexity of the expected loss]
\label{ass:smoothness_and_convexity}
The expected risk $\mathcal{R}$ is twice continuously differentiable and strictly convex.
\end{assumption}
To proceed with our analysis, we note that, by construction, we have:
\begin{equation*}
    \mathbb{E}_{\pi^{(t)}}[\vtheta] = \vmu^{(t)}, \quad Cov_{\pi^{(t)}} (\vtheta)=\Sigma^{(t)}.
\end{equation*}
We also recall that:
\begin{equation*}
    \mathcal{R}(\pi^{(t)}) \coloneqq \mathbb{E}_{\vtheta \sim \pi^{(t)}}[\mathcal{R}_{\vtheta}],
\end{equation*}
where $\mathcal{R}_{\vtheta}$ is the expected loss.\\
Our goal is to express this expected risk in terms of $\mathcal{R}$ evaluated at the prior mean $\vmu^{(t)}$. Let $\vdelta \coloneqq \vtheta - \vmu^{(t)}$, so by construction:
\begin{equation*}
    \mathbb{E}_{\pi^{(t)}}[\vdelta] = 0, \quad \mathbb{E}_{\pi^{(t)}}[\vdelta \vdelta^T] = \Sigma^{(t)}.
\end{equation*}
Starting from a second-order Taylor expansion:
\begin{equation}
    \label{eq:expansion_R_theta}
    \mathcal{R}_{\vtheta} = \mathcal{R}(\vmu^{(t)} + \vdelta) \sim \mathcal{R}_{\vmu^{(t)}} + \nabla\mathcal{R}_{\vmu^{(t)}}^T \vdelta + \frac{1}{2} \vdelta^T H(\vmu^{(t)}) \vdelta + O(\|\vdelta\|^3),
\end{equation}
where $H(\vmu^{(t)})$ is the Hessian of $\mathcal{R}$ at $\vmu^{(t)}$. Applying $\mathbb{E}_{\pi^{(t)}}[\cdot]$ to all terms:
\begin{equation}
\label{eq:taylor_expansion}
    \mathbb{E}_{\pi^{(t)}}[\mathcal{R}_{\vtheta}] = \mathcal{R}_{\vmu^{(t)}} + \nabla\mathcal{R}_{\vmu^{(t)}}^T \underbrace{\mathbb{E}_{\pi^{(t)}}[\vdelta]}_{=0} + \frac{1}{2}\mathbb{E}_{\pi^{(t)}}[\vdelta^T H(\vmu^{(t)}) \vdelta].
\end{equation}
Since $\vdelta^T H \vdelta$ is a scalar, it is equal to its own trace and trace is cyclic:
\begin{equation*}
    \vdelta^T H \vdelta = Tr(\vdelta^T H \vdelta) = Tr(H \vdelta \vdelta^T).
\end{equation*}
Taking the expectation:
\begin{equation*}
    \mathbb{E}[\vdelta^T H \vdelta] = Tr(H \mathbb{E}[\vdelta \vdelta^T]) = Tr(H \Sigma^{(t)}).
\end{equation*}
We finally note that the third-order term of \eqref{eq:expansion_R_theta} vanishes in expectation for symmetric priors (satisfied by our particular case of Gaussian priors).\\
Now, substituting into Equation \eqref{eq:taylor_expansion}, we obtain:
\begin{equation}
\label{eq:R_expansion}
    \mathcal{R}(\pi^{(t)}) \sim \underbrace{\mathcal{R}_{\vmu^{(t)}}}_{\text{Mean Risk}} +  \underbrace{\frac{1}{2}Tr(H(\vmu^{(t)}) \Sigma^{(t)})}_{\text{variance penalty}}.
\end{equation}
By examining the Bayesian Risk change $\Delta \mathcal{R}^{(t+1)}$ across iterations, we note that it can decrease even with claims leading to increase of Mean Risk.
\begin{equation}
    \label{eq:delta_R}
    \Delta \mathcal{R}^{(t+1)} = \mathcal{R}(\pi^{(t+1)}) -\mathcal{R}(\pi^{(t)}) = \mathcal{R}_{\vmu^{(t+1)}} -\mathcal{R}_{\vmu^{(t)}} + \frac{1}{2}Tr(H\Sigma^{(t+1)}) -\frac{1}{2}Tr(H\Sigma^{(t)}).
\end{equation}
The change of the expected loss $\Delta \mathcal{R}$ is indeed the contribution of two terms: the difference of Mean Risk and the difference of variance penalty.\\
\\
\textbf{Variance penalty}. As an accepted claim updates a single coordinate $i$, shrinking $\sigma^2_{ii}$ through the harmonic-mean update while leaving every other entry of $\Sigma^{(t)}$ fixed, so the induced change in the penalty is:
\begin{equation}
\label{eq:variance_penalty}
    \frac{1}{2}Tr(H\Sigma^{(t+1)}) -\frac{1}{2}Tr(H\Sigma^{(t)}) = \frac{1}{2} H_{ii} \Delta \sigma_{ii}^2,
\end{equation}
Where
\begin{equation*}
    \sigma_{ii}^{2 \ (t+1)} = \frac{\sigma_{ii}^{2 \ (t)} \tilde{\tau}_{t+1}^2}{\sigma_{ii}^{2 \ (t)} + \tilde{\tau}_{t+1}^2} \Rightarrow \Delta \sigma^2_{ii} = \sigma_{ii}^{2 \ (t+1)} - \sigma_{ii}^{2 \ (t)} = -\frac{(\sigma_{ii}^{2 \ (t)})^2}{\sigma_{ii}^{2 \ (t)} + \tilde{\tau}_{t+1}^2} \leq 0.
\end{equation*}
Since $H$ is semidefined positive from Assumption \ref{ass:smoothness_and_convexity}, the penalty change \eqref{eq:variance_penalty} is negative, with magnitude depending only on the credibility-adjusted claim variance $\tilde{\tau}_{t+1}^2 = \tau^2_{c_{t+1}}/\gamma_{t+1}$ (Appendix~\ref{app:gaussian_update}). When prior is diffuse (large $\sigma_{ii}^{2 \ (t)}$) and the new claim is tight (small $\tilde{\tau}_{t+1}^2$), $\Delta \sigma^2_{ii} \propto -\sigma_{ii}^{2 \ (t)}$ is large and this term may dominate the total change $\Delta \mathcal{R}^{(t+1)}$.\\
\\
\textbf{Mean Risk}. By Assumptions~\ref{ass:gaussian}, an update on coordinate $i$ leaves all other coordinates of $\vmu^{(t)}$ and $\Sigma^{(t)}$ unchanged, so the analysis reduces to a univariate problem along $i$. We therefore drop the index $i$ and write $\mu^{(t)}$, $\sigma^{2\,(t)}$, $\nabla R$ and $H$ for $\mu^{(t)}_i$, $\sigma^{2\,(t)}_{ii}$, $\nabla_i R$ and $H_{ii}$.\\
Now we study the change in the Mean Risk induced by a new claim through a second-order Taylor expansion:
\begin{equation} \label{form:expansion_mean_risk}
    \Delta \mathcal{R}_{\mu}^{(t+1)} = \mathcal{R}_{\mu^{(t+1)}} -\mathcal{R}_{\mu^{(t)}} = \nabla \mathcal{R}_{\mu^{(t)}} \Delta \mu +\frac{1}{2}H(\mu^{(t)})(\Delta \mu)^2 + o((\Delta \mu)^2),
\end{equation}
where, according to the Gaussian update rule (Appendix \ref{app:gaussian_update}), we introduce a new claim $c_{t+1}$, with mean $\mu_{c_{t+1}}$:
\begin{equation*}
    \Delta \mu = \mu^{(t+1)} - \mu^{(t)} = \frac{\sigma^{2 \ (t)}(\mu_{c_{t+1}} - \mu^{(t)})}{\sigma^{2 \ (t)} + \tilde{\tau}_{t+1}^2}.
\end{equation*}
Contrasting this expression directly with the variance penalty one, here the leading term is $\nabla \mathcal{R} \Delta \mu$, which is first-order in the mean shift and carries the claim direction through $sign(\Delta \mu) = sign(\mu_{c_{t+1}} - \mu_i^{(t)})$.\\
Therefore, the first-order term $\nabla \mathcal{R} \Delta \mu$ is negative (risk decreases) exactly when the claim moves the mean opposite to the gradient, i.e. down the descent direction.\\
The second-order term $\frac{1}{2}H(\mu^{(t)})(\Delta \mu)^2 \geq 0$ is always harmful, penalising the magnitude of the move regardless of direction (the overshoot penalty). This term is direction-independent.\\
\\
\textbf{Comparison of the two notions.} The two definitions of correctness, Definitions \ref{def:mean_correctness} and \ref{def:correctness}, measure
fundamentally different things: covariance correctness is \emph{direction-insensitive} and detects a general gain of information, while
mean correctness is \emph{direction-sensitive} and detects claim validity to improve the expected risk.
\subsubsection{Overshooting safeguard}
\label{app:overshooting safeguard}
Gradient alignment implies $\nabla \mathcal{R}_{\mu^{(t)}}\Delta\mu = -|\nabla \mathcal{R}_{\mu^{(t)}}||\Delta\mu|$ and, to guarantee improvement, we need $\Delta \mathcal{R}_{\mu}^{(t+1)} = -|\nabla \mathcal{R}_{\mu^{(t)}}||\Delta \mu| +\frac{1}{2}H(\mu^{(t)})(\Delta \mu)^2 < 0$.
\\
We note that direction sensitivity is conditional on the second order expansion, i.e. it survives as long as the first-order term dominates the (direction-independent) overshoot penalty, whenever
\begin{equation*}
    \big|\nabla\mathcal{R}_{\mu^{(t)}}\,\big|\big|\Delta\mu\big| \;>\; \tfrac{1}{2}H(\mu^{(t)})(\Delta\mu)^2.
\end{equation*}
For this reason, in what follows we introduce an \emph{overshoot safeguard}. Rather than integrating any accepted claim $c_t$ as it is, we admit it into the prior only if it satisfies the no-overshoot condition
\begin{equation}
\label{form:overshooting}
    |\Delta\mu| \;<\; \frac{2\,\big|\nabla\mathcal{R}_{\mu^{(t)}}\big|}{H_{ii}(\mu^{(t)})}.
\end{equation}
When $|\Delta\mu|$ violates this bound, we truncate the claim to the first value so that Equation~\ref{form:overshooting} is satisfied.

\subsection{Sample Efficiency}
\label{sec:mean-risk-efficiency}
In this section we analyze the property of the SVIPE priors in reducing sample-size complexity relative to an uninformative baseline, under Assumptions~\ref{ass:gaussian} and~\ref{ass:smoothness_and_convexity}. Proofs of the results in this section are given in Appendix~\ref{app:mean-risk-proofs}.\\
\\
By Assumption~\ref{ass:gaussian} and Equation~\eqref{eq:Sigma_update}, the prior at round $t$ is exactly $\pi^{(t)} = \mathcal{N}\big(\vmu^{(t)}, \Sigma^{(t)}\big)$, and its precision matrix decomposes as
\begin{equation}
  \big(\Sigma^{(t)}\big)^{-1} \;=\; \big(\Sigma^{(0)}\big)^{-1} + \widetilde{\Lambda}^{(t)},
  \qquad
  \widetilde{\Lambda}^{(t)} \;:=\; \sum_{j=1}^{t} \frac{\gamma_{j}}{\tau^{2}_{c_{j}}}\, \bold{e}_{i_j} \bold{e}_{i_j}^{\top},
\label{eq:Lambda-decomp}
\end{equation}
where $i_j$ denotes the coordinate targeted by the claim $c_j$, and rejected rounds contribute nothing since $\gamma_j = 0$.
Both terms are diagonal, so $\Sigma^{(t)}$ is diagonal: the initial precision is augmented, coordinate by coordinate, by the credibility-weighted precisions $\gamma_j/\tau^2_{c_j} = 1/\tilde{\tau}^2_j$ of the claims accepted on that coordinate. Throughout this Section, since the results below hold at every round $t \geq 0$, we drop the superscript $t$ from our notation. Writing $J_{n}$ for the total observed Fisher information,
the posterior precision after $n$ observations is
\begin{equation}
  A_{n} \;:=\; \Sigma^{-1} + J_{n},
\label{eq:An}
\end{equation}
and the SVIPE posterior mean is the precision-weighted blend
\begin{equation}
  \vmu^{(n)}_\text{post} \;=\; A_{n}^{-1}\!\left(\Sigma^{-1}\,\vmu +J_{n}\hat{\vtheta}_{n}\right),
\label{eq:postmean}
\end{equation}
where $\hat{\vtheta}_n$ denote the maximum likelihood estimator on $n$ observations and for simplicity we write $\vmu^{(t)}$ as $\vmu$. Under the regularity conditions of \citet{andersen1982cox}, $\hat{\vtheta}_n$ is consistent for the optimum $\vtheta^\star$ and asymptotically normal, $\hat{\vtheta}_n \approx \mathcal{N}\big(\vtheta^\star, J_n^{-1}\big)$.\\
Equation \eqref{eq:postmean} shows that the posterior mean relies on the elicited information when data are scarce ($J_{n}$ small) and on the MLE $\hat{\vtheta}_{n}$ as data accumulate.

\begin{restatable}{theorem}{RPostExpansion}
\label{thm:Rexpansion}
Under Assumptions~\ref{ass:gaussian} and ~\ref{ass:smoothness_and_convexity} and taking expectations over the data,
the expected excess Mean Risk relative to $\vmu^{(n)}_\text{post}$ gives
\begin{equation}
  \mathbb{E}\bigl[\mathcal{R}_{\vmu^{(n)}_\text{post}}\bigr]-\mathcal{R}(\vtheta^{\star})
  \;=\;
  \underbrace{\tfrac{1}{2}\,b_{n}^{\top}H\,b_{n}}_{\displaystyle\text{distance from $\theta^*$}}
  \;+\;
  \underbrace{\tfrac{1}{2}\,\mathrm{Tr}\!\bigl(H\,\mathrm{Cov}(\vmu^{(n)}_\text{post})\bigr)}_{\displaystyle\text{variance across data
}},
\label{eq:bv-decomp}
\end{equation}
where
\begin{equation}
  b_{n} \;=\; A_{n}^{-1}\Sigma^{-1}\bigl(\vmu-\vtheta^{\star}\bigr),
  \qquad
  \mathrm{Cov}(\vmu^{(n)}_\text{post}) \;=\; A_{n}^{-1}J_{n}A_{n}^{-1}
\label{eq:bn-cov}
\end{equation}
are, respectively, the bias (systematic pull of the estimate toward the elicited mean) and the
covariance of the posterior mean. The bias vanishes exactly
when $\vmu=\vtheta^{\star}$.
\end{restatable}
\subsubsection{The posterior-spread bound and its monotonicity}
\label{sec:mreff-bound}
The two terms in~\eqref{eq:bv-decomp} behave differently as information accumulates. In this section we analyze their properties, depending on the sample-size n. We first introduce the \emph{posterior-spread penalty} defined as
\begin{equation}
  V(A_{n}) \;:=\; \tfrac{1}{2}\,\mathrm{Tr}(H A_{n}^{-1}).
\label{eq:V}
\end{equation}
The following inequality holds:
\begin{restatable}[Posterior-spread penalty]{theorem}{thmVBound}
\label{thm:v-bound}
Under Assumptions~\ref{ass:gaussian} and \ref{ass:smoothness_and_convexity}, the variance contribution
in~\eqref{eq:bv-decomp} is bounded by the posterior-spread penalty at every sample
size:
\begin{equation}
  \tfrac{1}{2}\,\mathrm{Tr}\!\bigl(H\,\mathrm{Cov}(\vmu^{(n)}_\text{post})\bigr)
  \;\leq\; V(A_{n}).
\label{eq:var-bound}
\end{equation}
Moreover, $V(A_{n})$ is strictly decreasing in $A_{n}$, since every unit of information,
whether elicited or observed, strictly increases the precision.
\end{restatable}
As a consequence, $V(A_{n})$ is a
valid upper bound on the excess mean risk whenever $\vmu=\vtheta^{\star}$ (unbiased estimate), and it decreases, as precision increases, with every accepted claim (monotonic variance reduction, Section \ref{sec:variance reduction}) or additional observation.\\
\\
This observation leads to the following result on the sample-size complexity reduction of the SVIPE prior. We assume that the observed information grows linearly with the sample size (Assumption \ref{ass:info}).
\begin{assumption}
\label{ass:info}
The observed information $J_n$ grows linearly with the number of subjects:
\[
  J_n = n\bar{J},
\]
where $\bar{J} \succ 0$ is the per-subject Fisher information at $\vtheta^\star$.
\end{assumption}
This holds asymptotically for standard Cox model regularity conditions, since $n^{-1}J_n \to \bar{J}$ in probability \citep{andersen1982cox}.

\begin{restatable}[Effective sample size]{theorem}{propMREff}
\label{prop:mr-eff}
Suppose $\vmu=\vtheta^{\star}$, let Assumptions~\ref{ass:gaussian}, \ref{ass:smoothness_and_convexity} and \ref{ass:info} hold.
To attain any fixed target value of the posterior-spread bound
$V(A_{n})$, the SVIPE prior requires fewer observations than the baseline
$\pi^{(0)}=\mathcal{N}(\vmu^{(0)},\Sigma^{(0)})$ by
\begin{equation}
  \boxed{n_{0}-n_{n} \;=\; \bar{J}^{-1}\widetilde{\Lambda}\;\succeq\;0,}
\label{eq:mr-saving}
\end{equation}
where $\widetilde{\Lambda}$ is defined in~\eqref{eq:Lambda-decomp}. In the Gaussian setting (Assumption \ref{ass:gaussian}), per covariate $i$,
each accepted claim of type $c_{t}$ on coordinate $i$ contributes
\begin{equation}
  n_{\mathrm{prior},i}
  \;=\; \frac{\gamma_{t}/\tau_{c_{t}}^{2}}{\bar{J}_{ii}}
  \;=\; \frac{1/\tilde{\tau}_{t}^{2}}{\bar{J}_{ii}}
\label{eq:nprior}
\end{equation}
equivalent observations, larger for a more credible claim (larger $\gamma_{t}$) and
smaller for a covariate that the data already describe well (larger $\bar{J}_{ii}$).
\end{restatable}
When $\vmu\neq\vtheta^{\star}$, the bias in~\eqref{eq:bv-decomp} no longer
vanishes, as it shrinks as data accumulate (since $b_{n}=A_{n}^{-1}\Sigma^{-1}(\vmu^{(t)}-
\vtheta^{\star})\to 0$ as $J_{n}\to\infty$), but more slowly than the variance. In this case, the variance saving is always non-negative, but SVIPE is advantageous while this saving outweighs the bias
cost (low-data regime) and is overtaken once enough observations arrive.

\subsection{Finite termination}\label{sec:finite_termination}
We conclude our theory by providing termination conditions for both outer and inner loops.\\
\\
\textbf{Outer Loop termination}. 
\begin{definition}[Expected Information Gain]
Given posterior $\pi^{(t-1)}$ and candidate question $q_t$, the expected information gain is 
\begin{eqnarray*}
  \textrm{EIG}(q_t) \overset{\triangle}{=}  \mathbb{E}\left[ KL(\pi^{(t)} || \pi^{(t-1)}) |\mathcal{F}_{t-1}\right],
\end{eqnarray*}
where the expectation is over the stochastic expert response and Verifier verdict induced by asking $q_t$.    
\end{definition}

\begin{assumption}[Finite elicitation capacity]\label{assumption:finite_capacity}
There exists a constant $C < \infty$ such that the mutual information $I(\vtheta; W_{1:\infty}) \leq C$, where $W_{1:\infty} \overset{\triangle}{=} (W_1, W_2, \ldots)$ denotes the full infinite transcript all events $W_t = (c_t, V_t)$. We call $C$ the \emph{information capacity of the elicitation}.
\end{assumption}    

\begin{definition}[EIG stopping rule]\label{def:eig_stopping}
Fix a threshold $\varepsilon > 0$.  The outer loop stops at the first round $n$ at which the maximum achievable EIG falls below $\varepsilon$:
\begin{equation}
  n  \overset{\triangle}{=} \inf\!\left\{
    t \geq 1 : \max_{q \in \mathcal{Q}_t} \operatorname{EIG}(q) \leq \varepsilon
  \right\}.
  \label{eq:eig_stopping}
\end{equation}
Equivalently, for all $t < n$: $\operatorname{EIG}(q_t) > \varepsilon$.
\end{definition}
\begin{restatable}[Capacity-Based Information-Theoretic Termination]{theorem}{CBITheoreticTermination}
\label{theo:capacity_based_termination} 
Under Assumption \ref{assumption:finite_capacity} and the EIG stopping rule \eqref{eq:eig_stopping} at threshold $\epsilon > 0$, the SVIPE outer loop terminates almost surely and:
\begin{eqnarray*}
    \mathbb{E}[n] \leq \frac{C}{\epsilon}.
\end{eqnarray*}
\end{restatable}
\textbf{Inner Loop termination}.\\
While in Section \ref{sec:inner}, we say that the inner loop terminates at $k_{max}$, in Appendix \ref{app:inner_termination} we provide additional bounds for the termination of the inner loop based on a set of increasingly permissive assumptions. In particular, we can derive a general demonstration based on an equivalent $EIG$ bound stopping rule as for the outer loop: 
\begin{restatable}[EIG-based inner loop termination]{theorem}{EIGInnerLoop}
\label{theo:finite_termination_inner_loop}
Let $\gamma_t^{\mu,*}$ denote the (latent) critical threshold of the claim.
Define the inner-loop expected information gain at step $k$ as the conditional mutual information between the critical threshold and the history of evidence units $(e_{t,k})$ across inner iterations:
\begin{equation}
  \mathrm{EIG}_{\mathrm{inner}}(k)
  \overset{\triangle}{=}
  I\!\left(\gamma_t^{\mu,*};\, e_{t,k}\mid e_{t,0},\ldots,e_{t,k-1}\right).
  \label{eq:inner_eig_clean}
\end{equation}
Assume the total information capacity is finite: $I(\gamma_t^{\mu,*};\mathcal{E}_t)\le \mathcal{C}_{\mathrm{inner}}<\infty$.
Under the stopping rule that halts when
$\mathrm{EIG}_{\mathrm{inner}}(k)\le \varepsilon_{\mathrm{inner}}$, the
expected number of retrieved evidence units satisfies
\begin{equation}
  \mathbb{E}[k_{\mathrm{stop}}]
  \;\le\;
  \frac{\mathcal{C}_{\mathrm{inner}}}{\varepsilon_{\mathrm{inner}}}.
  \label{eq:inner_it_clean}
\end{equation}
\end{restatable}

\subsection{Variance reduction}\label{sec:variance reduction}
In this section, we formulate a theorem relative to variance reduction, under Assumption \ref{ass:gaussian}.\\
Intuitively, each prior update incorporates additional information and reduces the dispersion on the predictions, leading to a more concentrated predictive distribution. 
\begin{restatable}[Variance Reduction for Linear Predictions]{theorem}{VarianceReduction}
\label{theo:variance_reduction}
Under the Gaussian prior and Gaussian constraint update, for every covariate vector $\mathbf{x} \in \mathbb{R}^p$ and every round $t$:
\begin{eqnarray*}
    \textrm{Var}_{\pi^{(t+1)}}(\vtheta^T\vx)\leq \textrm{Var}_{\pi^{(t)}}(\vtheta^T\vx),
\end{eqnarray*}
where the equality holds on rejected rounds.
\end{restatable}

\section{Practical Implementation}
\label{sec:implementation}

We illustrate practical instantiations of the SVIPE framework in two real-world predictive tasks: overall survival in metastatic lung cancer treated with immunotherapy \cite{reck2016}, and  in the Framingham Heart Study (FHS) cohort \cite{tsao2015cohort}.  For each task, a set of clinically relevant covariates was identified in collaboration with clinical domain experts. The elicitation targeted both direction and magnitude of the covariates effect on the hazard function, expressed as a Gaussian prior on the corresponding log-hazard-ratio parameter $\theta_i$ and base survival probability.\\
\\
\textbf{Querying agent.}
With the assistance of domain experts, we designed structured prompts encoding clinically relevant queries for each covariate and prediction task.  Each prompt specifies the clinical context, the covariate of interest, and the type of information requested.  Representative examples of these prompts are provided at \url{https://gitlab.inria.fr/gforoni/svipe.git}. At each outer-loop iteration, the query agent selects the next covariate to elicit and instantiates the corresponding prompt.\\
\\
\textbf{Expert agent.}
Two alternative Expert agents were deployed: Claude Sonnet~4.6 \cite{claude_sonnet_2026} and GPT-5.5 ~\cite{gpt_5_5_2026}. Given a query prompt, the model retrieved relevant published evidence from PubMed, synthesised the retrieved information, and produced a structured response comprising: (i) a point estimate and uncertainty range for the log-hazard-ratio $\theta_i$, encoding the elicited prior, and (ii) the supporting published references from which the estimate was derived.\\
\\
\textbf{Verifier agent.}
The Verifier role was performed by a clinical domain expert, which assessed each elicited claim and its supporting evidence according to
a structured scoring rubric. The rubric establishes the SVIPE credibility score $\gamma_t \in [0, 1]$ based on two primary criteria: 1) \textbf{Source credibility}: the type and quality of the supporting evidence retrieved from PubMed is scored on an ordinal scale reflecting evidence hierarchy. Systematic reviews and meta-analyses receive the highest weight, followed by randomised controlled trials, prospective cohort and retrospective studies, and single case reports; 2) \textbf{Quantitative precision}: the quality of the retrieved quantitative information is assessed, including the specificity of the reported effect size, the availability of confidence intervals or standard errors, the sample size of the supporting study, and the degree of alignment between the study population and the target clinical cohort. The final score $\gamma_t$ is a weighted combination of these two criteria.  A claim receiving $\gamma_t$ above a minimum threshold
$\gamma_{\min} = \frac{1}{2}$ is accepted and used to update the prior via
equation~\eqref{eq:updating_formula}; otherwise the Verifier either requests clarification (initiating the inner loop) or rejects the claim. The full scoring rubric and worked examples for both clinical tasks are provided in Appendix~\ref{app:weight_updating_rule} and ~\ref{app:example_update_weights}.\\
\\
\textbf{Resulting prior.}
Each accepted claim $c_t$ on covariate $i$ is converted to a Gaussian prior $\mathcal{N}(\mu_{c_t}, \tau_{c_t}^2)$ and the prior is updated according to the Gaussian constraint update. The final elicited prior $\pi^{(n)}$ is a multivariate Gaussian $\mathcal{N}(\vmu^{(n)}, \Sigma^{(n)})$ over the log-hazard-ratio vector $\vtheta$. Covariates for which no credible evidence was found, or for which all claims were rejected, retain the uninformative base prior $\mathcal{N}(0,\vsigma I)$.\\
\\
\textbf{Code availability.}
SVIPE implementation and elicited priors will be available at \url{https://gitlab.inria.fr/gforoni/svipe.git}. The MLC dataset is proprietary data while the Framingham data is publicly available at the project's url \footnote{{\url{https://www.framinghamheartstudy.org/fhs-for-researchers/data-available-overview/}.}}. All experiments were conducted on Intel Xeon E5-2680 v2 CPUs hosted in computing nodes of our institutional cluster.

\section{Experiments}
\label{sec:experiments} 
In our experiments, we focus on the regression coefficients
$\theta_i$ associated with the linear predictor
$\vtheta^\top \mathbf{X}$ in the survival model.  Each coefficient
$\theta_i$ corresponds to a clinically relevant covariate of interest. The experiments are conducted using 10-fold cross-validation, with an 60/20/20 train/validation/test split.  
Additional details on the
practical elicitation procedure and Verifier configuration are reported in Appendices~\ref{app:implementation_survival}, \ref{app:weight_updating_rule} and~\ref{app:example_update_weights}. We evaluate two Expert agents, Claude Sonnet 4.6 and GPT-5.5; a comparison between the respective elicited priors is provided at \url{https://gitlab.inria.fr/gforoni/svipe.git}, together with the prompts used. All experiments were performed with PyMC version 5.25.1 \cite{pymc2023, pymc_v5251}.

\subsection{Datasets}
\label{sec:datasets}
We evaluate the proposed framework on two clinical datasets.\\ 
\\
\textbf{Metastatic Lung Cancer (MLC).}
This dataset from the hospital Centre Antoine Lacassagne (France)\footnote{{\url{https://www.centreantoinelacassagne.org/}.}} 
consists of a cohort of 214 metastatic lung cancer patients treated with immunotherapy, where the event of interest is overall survival within 18 months. The data include 7 baseline clinical covariates.\\
\\
\textbf{Framingham Heart Study (FHS).}
This is a publicly available longitudinal cohort of 4435 subjects designed to investigate cardiovascular risk factors \cite{tsao2015cohort}. In our experiments, we predict overall survival at 22 years and use 14 standard demographic and clinical covariates.\\
\\
The effectiveness of the SVIPE protocol was assessed by evaluating: i) soundness (Theorem \ref{theo:mean_soundness} and \ref{theo:soundness}), ii) variance reduction (Theorem \ref{theo:variance_reduction}), iii) sample efficiency and  overall predictive performance of the SVIPE parameters compared to those resulting from the uninformative and unverified prior (prior elicited without the verification step), iv) ablation study on the Verifier and v) experimental analysis of the Verifier calibration threshold $\gamma_t^{\mu, *}$. To evaluate the performance, we consider two standard survival analysis metrics, concordance index (C-index) and integrated Brier score (IBS), together with Bayesian Risk and Mean Risk.

\paragraph{Soundness.} 
\begin{figure}[t]
  \centering
\includegraphics[width=1.0\linewidth]{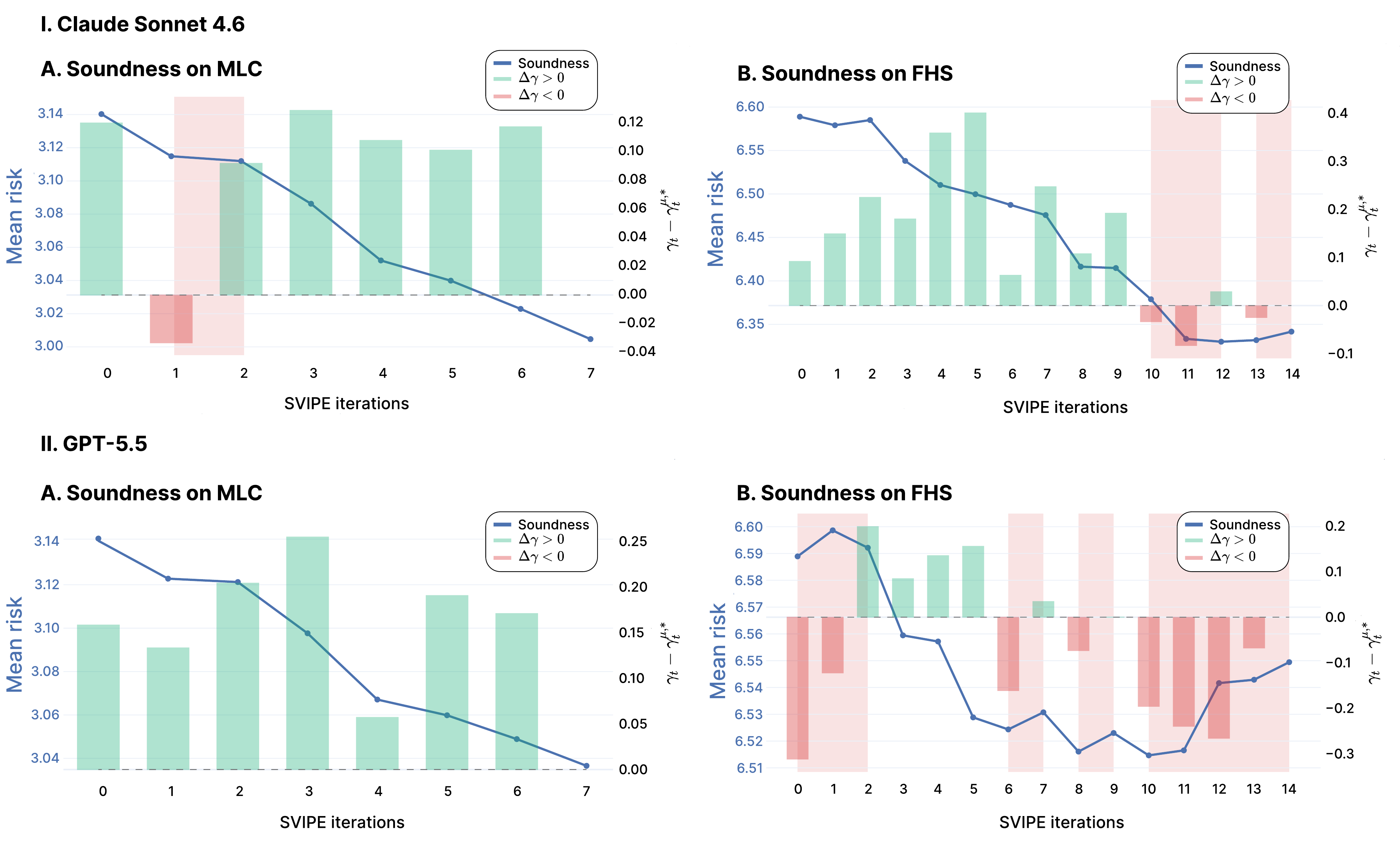}
\caption{Mean-risk soundness across SVIPE iterations, starting from uninformative $\pi^{(0)}$, for both the Expert agents. At each round we also report the difference between the empirical Verifier accuracy $\gamma_t$ (median value, green) and the empirical critical threshold $\gamma_t^{\mu,*}$. The red region indicates the interval over which the calibration assumption \ref{assuption:mean_calibr_cred} is violated. When this assumption does not hold, it is usually reported an increase on the averaged Mean Risk.}
\label{fig:mean_soundness}
\end{figure}
In Figure~\ref{fig:mean_soundness}, we report the empirical validation of (Mean Risk) soundness on both MLC and FHS datasets and Experts. Starting from the uninformative prior, the Mean Risk is recomputed after each SVIPE iteration as new feature-specific priors are incorporated. To ensure that the observed behavior does not depend on a particular elicitation trajectory, the experiment is repeated under $10$ random permutations of the feature integration order, and the reported curve correspond to the average across runs. Together with the averaged Mean Risk, we also report the difference between the median empirical Verifier accuracy $\gamma_t$ and the median empirical critical threshold $\gamma_t^{\mu,*}$ at each round. $\gamma_t$ is the running fraction of accepted claims whose asserted direction agrees with the descent direction, $\gamma_t = n_{\mathrm{correct}}/n_{\mathrm{accepted}}$, following the Definition \ref{def:mean_correctness} of correctness. This empirical quantification of $\gamma_t$ is thus an estimate of the calibration of the Verifier. $\gamma_t^{\mu,*}$ is estimated round-by-round with the formula derived in the Appendix~\ref{app:derivation_gamma}.\\
\\
In the MLC dataset, we observe a consistent, monotonic decrease in the expected Mean Risk across all rounds. In the FHS dataset, in the case of Claude Sonnet 4.6, there are $3$ rounds (out of $14$) where the expected Mean Risk increases, and, in the case of GPT-5.5, $7$ out of $14$. This can be explained by the breakdown of Assumption~\ref{assuption:mean_calibr_cred}: when $\gamma_t < \gamma_t^{\mu,*}$, the calibration hypothesis on the Verifier no longer holds, invalidating the SVIPE's soundess guarantee. As a result, we could appreciate a corresponding increase in the Mean Risk. This behavior is particularly evident in the GPT-5.5 FHS case.

\paragraph{Monotone variance reduction and soundness under covariance correctness definition.}
\begin{figure}[t]
    \centering
    \includegraphics[width=\linewidth]{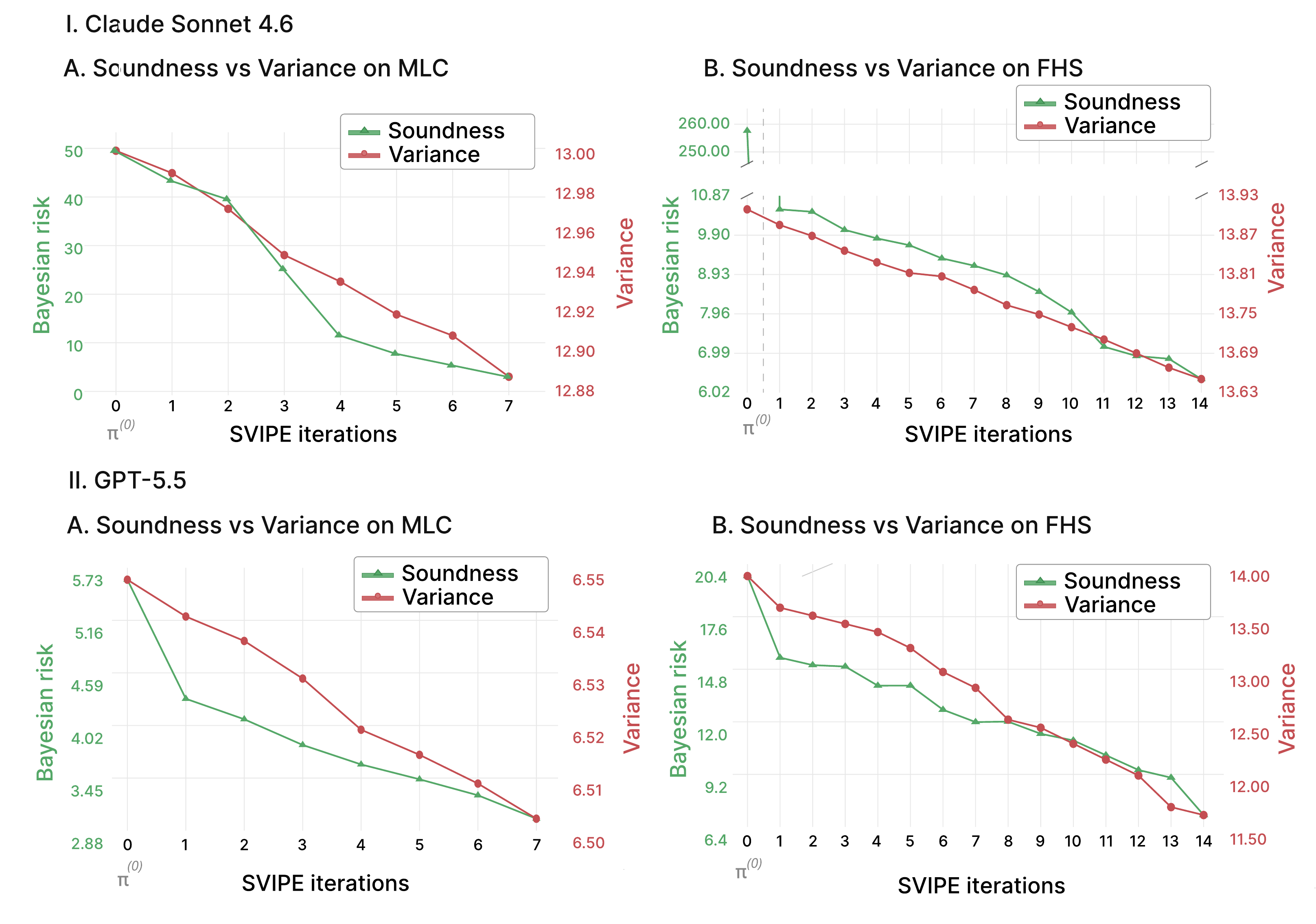}
    \caption{\small Monotone variance reduction and soundness under covariance correctness, on the MLC and FHS datasets, for both Claude Sonnet~4.6 and GPT-5.5 Experts. Starting from the uninformative prior $\pi^{(0)}$, we track the average predictive variance of the linear predictor $\vtheta^\top \vx$ and the Bayesian Risk at every SVIPE iteration. Across both datasets and both Experts, both quantities decrease monotonically at every iteration, in agreement with Theorem~\ref{theo:variance_reduction} and Theorem~\ref{theo:soundness}.}
        \label{fig:variance_soundness_covariance}
\end{figure}
Figure~\ref{fig:variance_soundness_covariance} reports the empirical validation of both the variance-reduction property (Theorem~\ref{theo:variance_reduction}) and the soundness property under the covariance-correctness Definition~\ref{def:correctness} (Theorem~\ref{theo:soundness}), on the MLC and FHS datasets, for both Claude Sonnet~4.6 and GPT-5.5 Experts. Starting from the uninformative prior $\pi^{(0)}$, we track the average predictive variance of the linear predictor $\vtheta^\top \vx$ (red) and the Bayesian Risk (green) as each feature-specific claim is incorporated. To ensure that the observed behaviour does not depend on a particular elicitation trajectory, the experiment is repeated under $10$ random permutations of the feature integration order, and the reported curves correspond to the average across runs. Across both datasets and both Experts, we observe a consistent, monotonic decrease in both quantities over successive iterations, in agreement with Theorems~\ref{theo:variance_reduction} and~\ref{theo:soundness}. In particular, differently from the case of mean-correctness Definition~\ref{def:mean_correctness} (Figure~\ref{fig:mean_soundness}), the soundness property holds empirically under the covariance correctness Definition~\ref{def:correctness}. This underlines how the elicited claims are always informative in terms of the variance penalty term, but not necessarily in terms of the Mean Risk, confirming that the two definitions of correctness measure different aspects of soundness.

\paragraph{Performance evaluation and sample efficiency.}
\begin{figure}[t!]
    \centering
    \includegraphics[width=\linewidth]{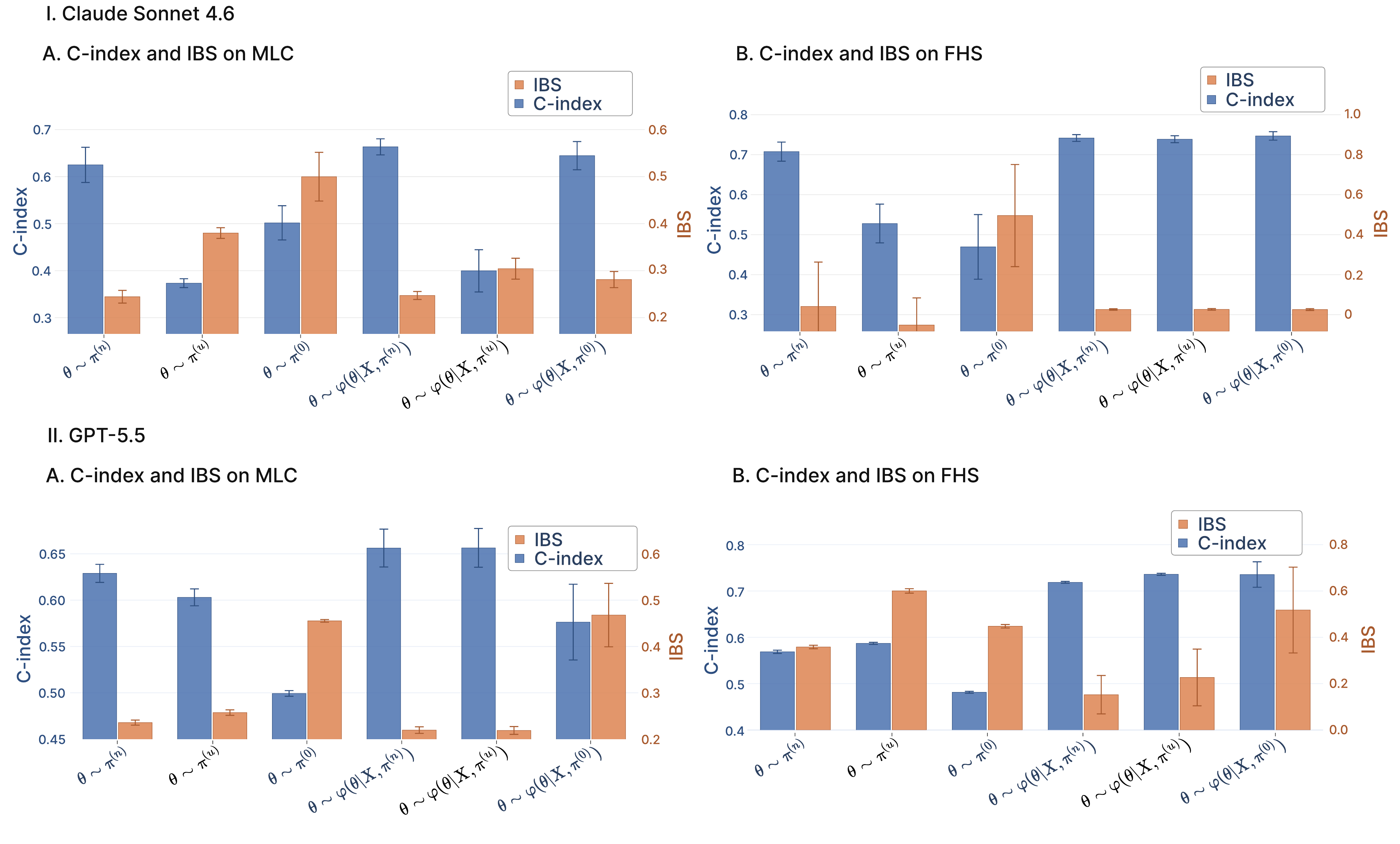}
    \caption{Predictive performance of SVIPE on the MLC and FHS datasets, in the case of Claude Sonnet 4.6 (I) and GPT-5.5 (II) Experts. Performance are reported in terms of C-index and IBS. SVIPE achieves its strongest improvements in the low-data regime (MLC dataset), while maintaining a favorable trade-off between discrimination and calibration.
}
    \label{fig:samples_performance}
\end{figure}
In this Section, we assess the elicited prior and the resulting posterior via two sets of metrics: C-index and IBS, then Bayesian and Mean Risk.\\
\\
Figure~\ref{fig:samples_performance} compares the predictive results on both datasets under six configurations: the prior predictive distribution under the uninformative prior $\pi^{(0)}$, the SVIPE-elicited prior $\pi^{(n)}$, and the unverified prior $\pi^{(u)}$ (prior obtained without applying the verification step), together with the corresponding posterior predictive distributions $\varphi(\vtheta\mid \mathbf{X},\pi^{(0)})$, $\varphi(\vtheta\mid \mathbf{X},\pi^{(n)})$, and $\varphi(\vtheta\mid \mathbf{X},\pi^{(u)})$. All results are reported using 10-fold cross-validation and show $95\%$ confidence intervals.\\
\\
Panel I shows that, already at the prior level, parameters sampled from the SVIPE prior ($\vtheta\sim\pi^{(n)}$) yield C-index and IBS values close to those achieved by the posterior optimized under the uninformative prior ($\vtheta\sim\varphi(\vtheta\mid \mathbf{X},\pi^{(0)})$). In MLC dataset, the unverified prior $\pi^{(u)}$, by contrast, performs markedly worse than $\pi^{(n)}$ at both the prior and posterior level. The posterior under the SVIPE prior ($\vtheta\sim\varphi(\vtheta|\mathbf{X},\pi^{(n)})$) achieves the best results overall.\\
\\
Panel II, consistently with Panel I, shows that SVIPE-elicited prior ($\vtheta\sim\pi^{(n)}$) and posterior $\varphi(\vtheta\mid \mathbf{X},\pi^{(n)})$ achieve the best trade-off between discrimination and calibration.\\
On FHS, the three posteriors achieve nearly identical performance. This is
expected given the size of the data set ($4435$ subjects): with this many
observations the likelihood dominates the prior, so the posterior becomes
largely insensitive to how the prior was specified. The benefit of an
informative prior is therefore concentrated in the low-data regime, as the MLC
results show.\\
\begin{figure}[t!]
    \centering
    \includegraphics[width=0.9\linewidth]{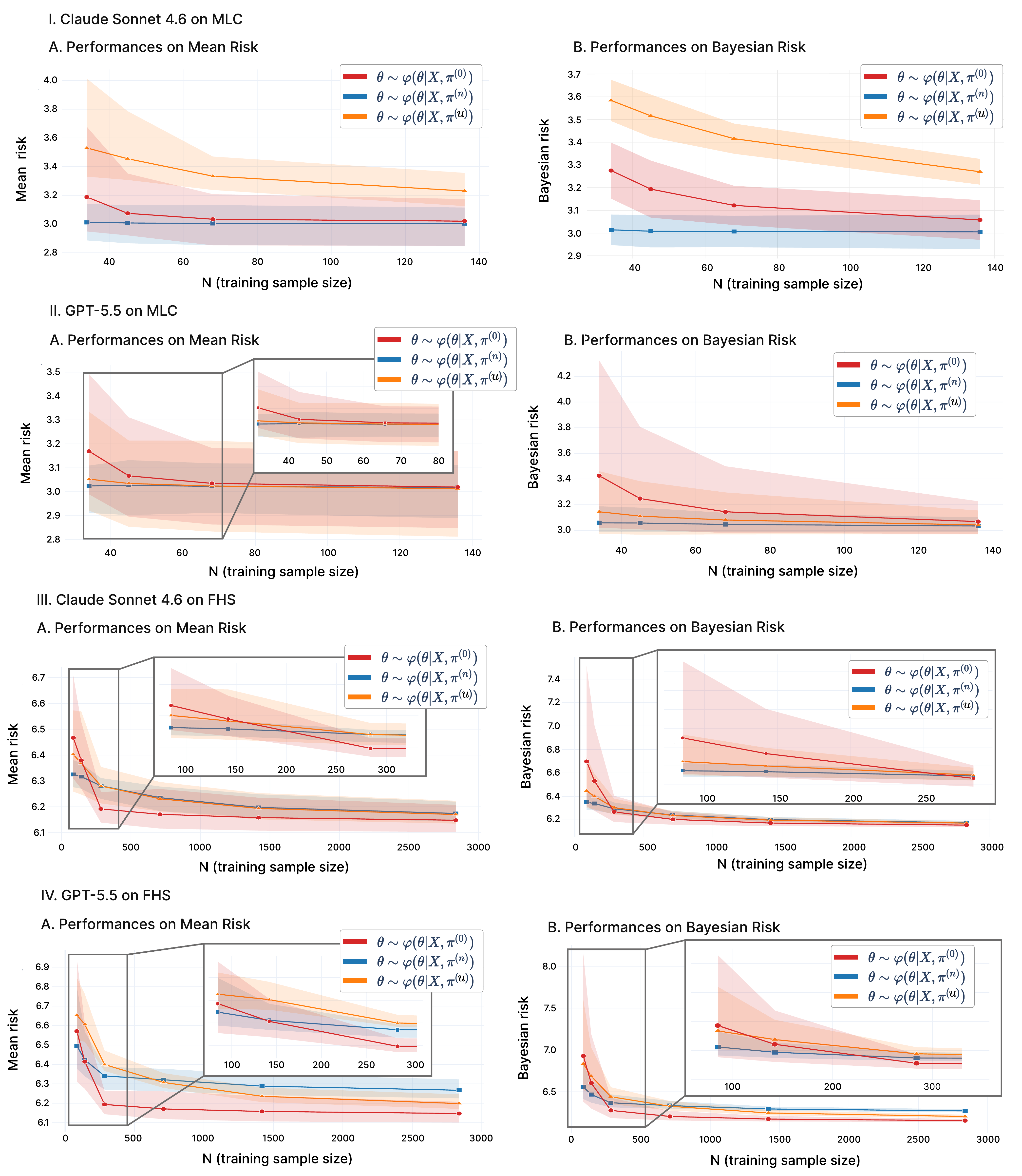}
    \caption{SVIPE-posterior performance on the MLC and FHS datasets, in the case of Claude Sonnet 4.6 and GPT-5.5 Expert. The figure reports the Mean (A) and Bayesian (B) Risk on held-out data as a function of the training sample size $N$, comparing the posterior under the uninformative prior $\varphi(\vtheta\mid \mathbf{X},\pi^{(0)})$, the SVIPE-elicited prior $\varphi(\vtheta\mid \mathbf{X},\pi^{(n)})$, and the unverified variant $\varphi(\vtheta\mid \mathbf{X},\pi^{(u)})$. Shaded regions denote one $95\%$CI across cross-validation folds.}
    \label{fig:mean_reduce_samples}
\end{figure}
\\
Figure~\ref{fig:mean_reduce_samples} investigates the performances of the posterior generated by SVIPE-elicited prior, comparing predictive performance as a function of the training sample size $N$. We report both Mean Risk (A) and Bayesian Risk (B) on held-out data for posterior relative to three priors: the uninformative baseline $\pi^{(0)}$ (red, $\varphi(\vtheta| \mathbf{X}, \pi^{(0)})$), the SVIPE-elicited informative prior $\pi^{(n)}$ (blue, $\varphi(\vtheta| \mathbf{X}, \pi^{(n)})$), and an unverified prior $\pi^{(u)}$, built from the same
claims extracted from the literature but without the verification step, (orange, $\varphi(\vtheta| \mathbf{X}, \pi^{(u)})$). Results are reported for both Claude Sonnet 4.6 (Panels I and III) and GPT-5.5 (Panels II and IV), on the MLC (Panels I and II) and FHS (Panels III and IV) datasets. All curves report the mean performance across 10-fold cross-validation, with shaded regions denoting $95\%$ confidence intervals.\\
\\
For Claude Sonnet 4.6 on MLC (Panel I), the posterior related to SVIPE-elicited prior consistently achieves lower risk than the uninformative baseline, with the largest gains observed in the low-data regime. In particular, the Bayesian Risk of the SVIPE prior is already close to its asymptotic level at approximately $N\approx35$ samples, while the posterior related to the uninformative baseline requires substantially more observations to reach a comparable level. The posterior based on unverified prior $\varphi(\vtheta| \mathbf{X}, \pi^{(u)})$, in contrast, provides no comparable improvement and exhibits consistently higher risk.\\
\\
The same qualitative behavior is observed on FHS with Claude Sonnet 4.6 (Panel III), although the differences between the priors become smaller as the sample size increases. In both datasets, the advantage of the SVIPE prior is most evident when training data are scarce, illustrating its ability to reduce the number of observations required to achieve a given level of predictive performance.\\
\\
Results obtained with GPT-5.5 as the Expert model (Panels II and IV) are qualitatively consistent with those obtained with Claude Sonnet 4.6. The SVIPE prior generally improves predictive performance relative to the uninformative baseline, particularly in the low-data regime, although the magnitude of the improvement is less pronounced. For high-data regime, the uninformative prior achieves a lower Mean Risk than the SVIPE-elicited one. This behaviour is fully explained by the analysis of
Section~\ref{sec:mean-risk-efficiency}: data discrepancy is large enough that the bias cost exceeds the variance saving within the observed sample-size range.

\paragraph{Ablation study.}
In this paragraph, we conduct an ablation on the Verifier's role. We report the concordance index (C-index), integrated Brier score (IBS), Mean Risk, and Bayesian Risk, each averaged with $95\%$ confidence intervals over $10$ cross-validation folds.\\
\begin{table*}[t]
\centering
\footnotesize
\caption{Ablation on the Verifier, MLC dataset. Best result on held-out test data in bold ($\pm$ 95\% CI over $10$ folds). The default model is Sonnet 4.6.}
\label{tab:ablation_Verifier_MLC}
\begin{tabular}{lcccc}
\toprule
\textbf{Configuration} & \textbf{C-index} & \textbf{IBS} & \textbf{Mean Risk} & \textbf{Bayesian Risk} \\
\midrule
Uninformative $\pi_0$ & 0.50 (0.49--0.50) & 0.45 (0.44--0.45) & 3.14 (3.06--3.22) & 5.61 (5.40--5.82) \\
Direct LLM            & 0.60 (0.58--0.62) & 0.27 (0.25--0.29) & 3.14 (3.01--3.28) & 3.13 (3.05--3.20) \\
Retrieval-only                  & 0.39 (0.36--0.41) & 0.36 (0.34--0.38) & 4.03 (3.70--4.34) & 4.31 (4.04--4.58) \\
Wrong prior           & 0.36 (0.34--0.37) & 0.32 (0.29--0.34) & 3.45 (3.34--3.52) & 3.48 (3.44--3.52) \\
Random $\gamma$                 & 0.55 (0.53--0.57) & 0.27 (0.26--0.29) & 3.09 (3.06--3.12) & 3.44 (3.27--3.61) \\
No clarification ($k_{\max}=0$) & 0.56 (0.53--0.58) & 0.26 (0.24--0.27) & 3.11 (2.99--3.22) & 3.20 (3.13--3.27) \\
SVIPE (GPT-5.5)                 & 0.63 (0.61--0.64) & 0.24 (0.23--0.25) & 3.04 (2.92--3.13) & 3.09 (3.03--3.14) \\
SVIPE (Claude Sonnet 4.6)       & \textbf{0.64 (0.63--0.66)} & \textbf{0.22 (0.21--0.23)} & \textbf{3.00 (2.90--3.09)} & \textbf{3.01 (2.95--3.07)} \\
\bottomrule
\end{tabular}
\bigskip
\centering
\footnotesize
\caption{Ablation on the Verifier, FHS dataset. Best result on held-out test data in bold ($\pm$ 95\% CI over $10$ folds). The default model is Sonnet 4.6.}
\label{tab:ablation_Verifier_FHS}
\begin{tabular}{lcccc}
\toprule
\textbf{Configuration} & \textbf{C-index} & \textbf{IBS} & \textbf{Mean Risk} & \textbf{Bayesian Risk} \\
\midrule
Uninformative $\pi_0$ & 0.50 (0.49--0.50) & 0.49 (0.47--0.51) & 6.59 (6.59--6.60) & 257.58 (235.47--279.69) \\
Direct LLM            & 0.61 (0.60--0.62) & 0.84 (0.83--0.84) & \textbf{6.29 (6.25--6.33)} & \textbf{6.30 (6.29--6.32)} \\
Retrieval-only                  & 0.51 (0.51--0.52) & 0.83 (0.82--0.83) & 19.08 (14.05--26.34) & 20.73 (17.96--23.50) \\
Wrong prior           & 0.29 (0.28--0.29) & \textbf{0.16 (0.16--0.17)} & 8.00 (7.91--8.06) & 8.00 (7.97--8.04) \\
Random $\gamma$                 & 0.60 (0.56--0.64) & 0.43 (0.37--0.49) & 6.37 (6.29--6.44) & 8.04 (7.36--8.73) \\
No clarification ($k_{\max}=0$) & \textbf{0.71 (0.71--0.72)} & 0.44 (0.43--0.46) & 6.35 (6.30--6.40) & 6.37 (6.35--6.39) \\
SVIPE (GPT-5.5)                 & 0.56 (0.55--0.57) & 0.37 (0.35--0.39) & 6.55 (6.51--6.59) & 7.04 (6.99--7.09) \\
SVIPE (Claude Sonnet 4.6)       & \textbf{0.71 (0.71--0.72)} & 0.32 (0.31--0.33) & 6.34 (6.28--6.40) & 6.36 (6.33--6.38) \\
\bottomrule
\end{tabular}
\end{table*}
We ablate on individual components of the SVIPE protocol itself (Tables \ref{tab:ablation_Verifier_MLC} and \ref{tab:ablation_Verifier_FHS}): 
\begin{itemize}
    \item \emph{Uninformative} prior $\pi^{(0)}$ (no elicitation)
    \item \emph{Direct LLM}. Baseline that queries the Expert agent without retrieving information from the literature
    \item \emph{Retrieval-only}. Baseline that integrates every retrieved claim unfiltered, with no verification step ($\gamma=1$)
    \item \emph{Wrong prior}. Baseline that deliberately inverts the elicited claim means.
    \item \emph{Random $\gamma$}. Random weights are introduced, instead of the ones established by the expert. We replace the Verifier scores with i.i.d. random weights $U \sim (0.1, 0.9)$ for each covariate. The sampled $\gamma$ both determines which claim is selected (verified (refined by the inner loop), initial claim (non refined by the inner loop), or uninformative) and scales its uncertainty exactly as in the main pipeline. We repeat this procedure for 10 independent runs.
    \item \emph{No clarification ($k_{\max}=0$)}. Starting from the initial unverified claim, the Verifier performs a single verification step without retrieving additional evidence ($k_{max}=0$), thereby preventing any further claim refinement.
\end{itemize}
The experiment shows that integrating every retrieved claim with $\gamma = 1$, thus removing the Verifier altogether, produces a large performance drop across all metrics. The integration of unfiltered literature claims leads to unreliable or mismatched claims entering the prior with full weight and pull it away from low-risk regions. Compared to SVIPE (Claude Sonnet~4.6), Retrieval-only incurs a Mean Risk increase of $34.3\%$ and a Bayesian Risk increase of $43.2\%$ on MLC, and $200.9\%$ and $225.9\%$ respectively on FHS.\\ 
In addition, in FHS, replacing the Verifier's scores with random weights has a smaller impact, in terms of performance degradation: Mean Risk changes little ($+0.5\%$), whereas Bayesian Risk rises more evidently ($+26.4\%$). Since the two quantities differ by the variance penalty $\tfrac{1}{2}\mathrm{Tr}\bigl(H(\vmu^{(t)})\Sigma^{(t)}\bigr)$ (Equation \eqref{eq:R_expansion}), calibrated weights act mainly through the prior covariance. Without calibrated scores, accepted claims still push the mean prior toward a reasonable estimate, hence the modest rise in Mean Risk, but fail to shrink $\Sigma^{(t)}$ appropriately at each step $t$. The prior covariance thus remains overinflated, and the variance penalty drives the Bayesian Risk up accordingly.\\
Removing the clarification step of the inner loop ($k_{\max} = 0$) has little effect on FHS, but a marked effect on MLC ($-12.5\%$ in C-index, compared to Claude Sonnet 4.6), showing that clarification remains beneficial, especially in the low sample size regime.\\
The ablation also show that inserting wrong prior (Wrong prior) is the most damaging changes in terms of c-index ($-43.8\%$ on MLC, $-59.2\%$ on FHS) and IBS ($+45.5\%$ on MLC, $-50.0\%$ on FHS, meaning that is always predicting the majority class event).\\
The Direct LLM baseline is competitive on the risk metrics, and on FHS even attains a slightly lower Bayesian Risk than SVIPE ($-0.8\%$ on Mean Risk and $-0.9\%$ on Bayesian Risk), but it is clearly worse in discrimination and calibration (in FHS, $-14.1\%$ in c-index and $+162.5\%$ in IBS). The Expert’s knowledge alone is therefore not sufficient for building an informative prior.\\
Lastly, running SVIPE with GPT-5.5 as the Expert preserves most of the
gains on MLC, but not on FHS. On FHS, GPT-5.5 returned no accepted claim for AGE, PREVSTRK and PREVAP, which therefore retain the uninformative prior (see Supplementary materials). Leaving AGE uninformative is particularly costly, since it is the strongest risk factor
elicited by Claude Sonnet 4.6 (see Supplementary materials).

\begin{figure}[t]
    \centering
    \includegraphics[width=\linewidth]{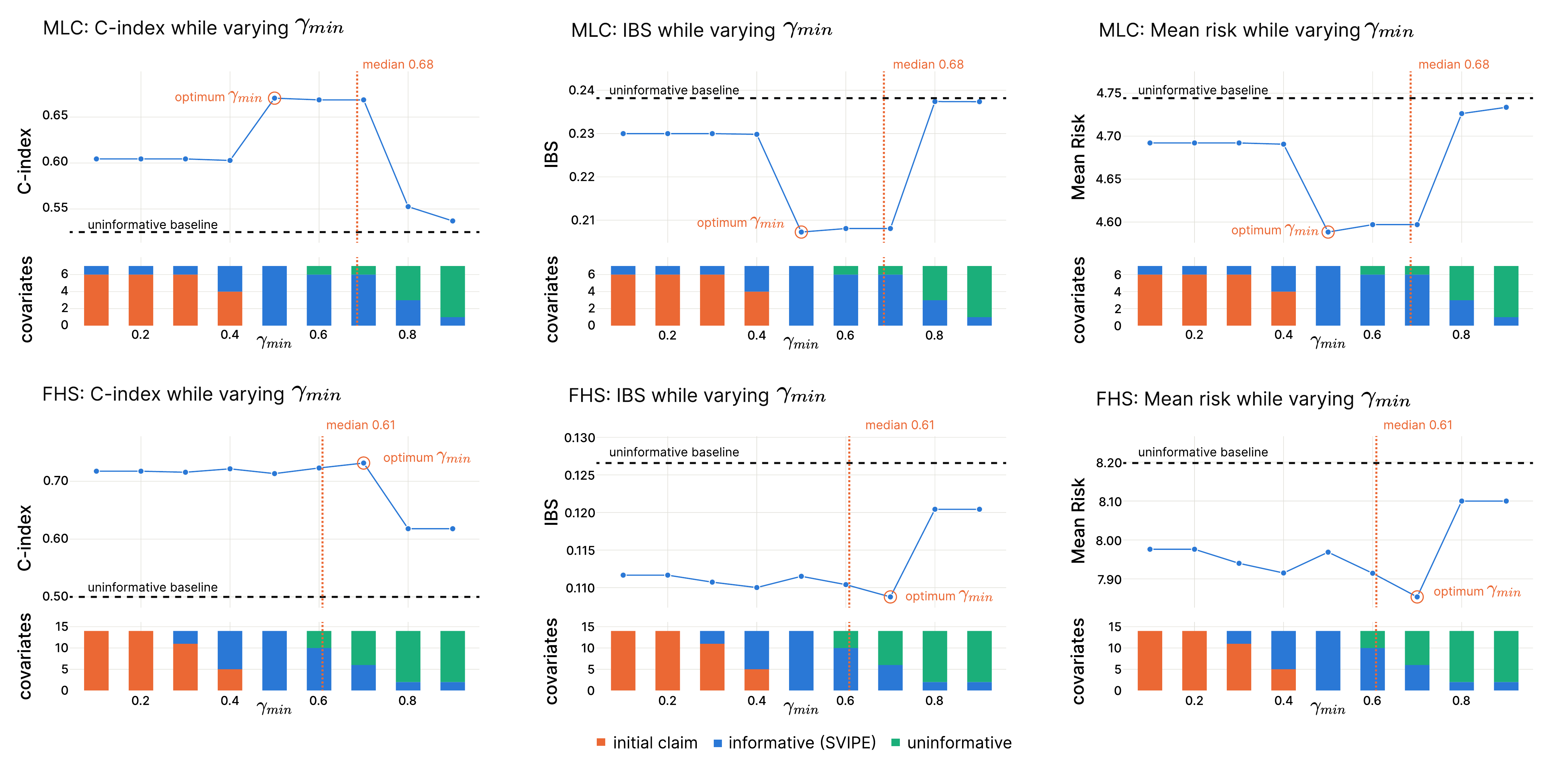}
    \caption{C-index, IBS and Mean Risk as a function of the acceptance floor $\gamma_{\min}$ on MLC and FHS; the dashed line marks the uninformative baseline.
    For each value of $\gamma_{\min}$, we also report the number of covariates whose final prior is associated with an initial (non-refined) claim (orange), a refined (SVIPE) claim (blue), or an uninformative claim (green).}
    \label{fig:gamma_min}
\end{figure}

\paragraph{Experimental analysis of $\gamma_t^{\mu,*}$.}
\label{app:validation_gamma_star_mu}
This section provides a practical assessment of the correctness threshold $\gamma_t^{\mu,*}$ and verifies that the computed correctness label agrees with ground truth. We design 3 experiments, where $\gamma_t^{\mu,*}$ is computed in closed form for the Cox partial loglikelihood on the training data (Equation \eqref{eq:def_gamma_t^mu,*}, Appendix \ref{app:derivation_gamma}). In this case, since $\gamma_t^{\mu,*}$ is bounded below by $\tfrac12$ but unbounded above as $|\nabla_i R_{\vmu^{(t)}}|\to 0$, its distribution across rounds and coordinates is right-skewed. We therefore summarise it by its median $\tilde\gamma^{\mu,*}$ on both \MLC{} and \FHS{}.
\paragraph{a)} We design controlled-injection experiments, where we control the fraction of correct claims $\delta\in\{0.1,\ldots,0.9\}$ we retrieve from the elicitation process. Each injection setting $\delta$ is repeated $10$ times and the wrong claims are modelled as the symmetric negation of the elicited mean of the original correct claims (Definition \ref{def:incorrect_claim}, Appendix \ref{app:derivation_gamma}). 
\begin{figure}[t]
    \centering
    \includegraphics[width=\linewidth]{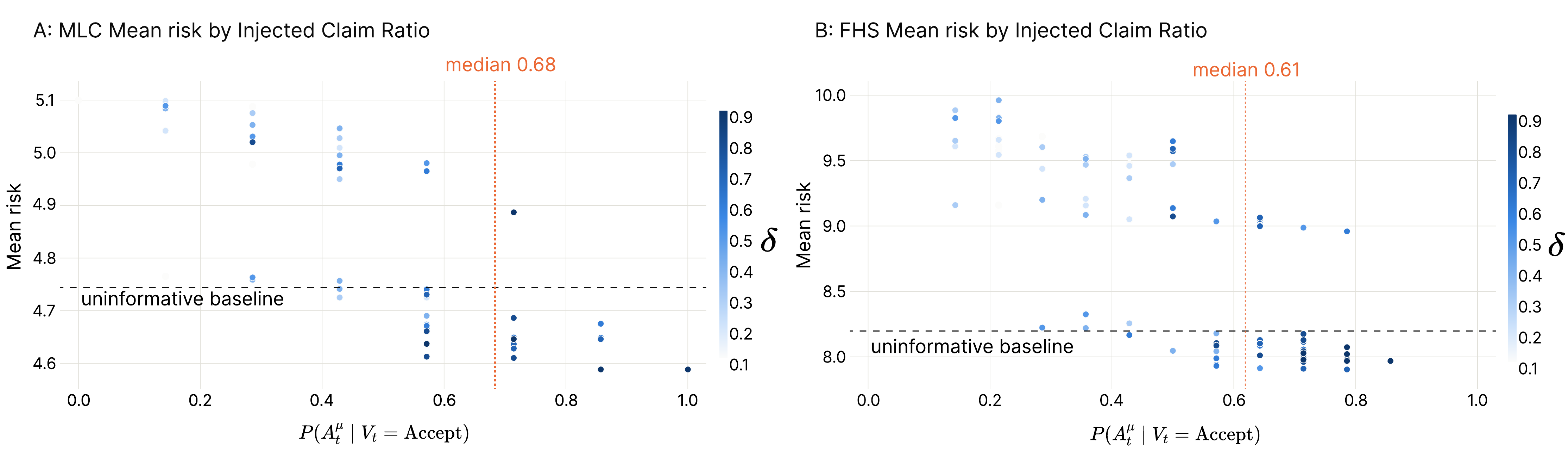}
    \caption{Controlled-injection test: final Mean Risk as a function of the
        empirical $\gamma_t = P(A_t^{\mu}\mid V_t = \text{Accept})$ of mean-correct accepted claims. Mean Risk drops below the uninformative baseline as the computed threshold $\tilde\gamma^{\mu,*}$ is crossed.}
    \label{fig:app_injection}
\end{figure}
The idea is to bypass the Verifier and directly admit a fraction $\delta$
of correct claims together with a fraction $1-\delta$ of incorrect ones. In this way, the empirical correctness
probability $\gamma_t$, computed as
\begin{equation*}
    \gamma_t = P(A_t^{\mu}\mid V_t = \text{Accept}) = \frac{\text{number of mean-correct claims}}{\text{number of accepted claims}},
\end{equation*}
is set externally and independent from the Verifier.\\
This experiment allow us to check whether the computed threshold $\gamma_t^{\mu,*}$ predicts the value of $\gamma_t$ at which
the Mean Risk resulting from the elicited prior falls below that of the uninformative baseline. We run the controlled-injection test, plotting at the end of every run the pair $\gamma_t = P(A_t^{\mu}\mid V_t = \text{Accept})$ and Mean Risk $\mathcal{R}_{\mu}$ (Figure \ref{fig:app_injection}).\\
The graph shows that the Mean Risk decreases with the resulting
$\gamma_t = P(A_t^{\mu}\mid V_t = \text{Accept})$ in our runs, dropping below the uninformative-prior baseline approximately as $P(A_t^{\mu}\mid V_t = \text{Accept})$ crosses the computed median threshold
$\tilde\gamma^{\mu,*}\approx 0.68$ (\MLC) and $\tilde\gamma^{\mu,*}\approx 0.61$ (\FHS); see
Figure~\ref{fig:app_injection}.
\paragraph{b)} Under the same setting of a), we assess the relationship between $\gamma_t$ (depending only on the Verifier) and $\gamma_t^{\mu,*}$ (depending only on local geometry of the loss).The controlled fraction of wrong claims $1-\delta$ simulate a progressively uncalibrated Verifier. As a result, the calibration assumption \ref{assuption:mean_calibr_cred}, $\gamma_t = P(A_t^{\mu}\mid V_t = \text{Accept}) \geq \gamma_t^{\mu, *}$ should not hold anymore. This is confirmed by the results of Table \ref{tab:accepted_claims}, showing that the proportion of accepted claims satisfying the calibration Assumption \ref{assuption:mean_calibr_cred} tracks the percentage of corrected claims $\delta$ (ranging from $1-14\%$ at low $\delta$ to $43-67\%$ at high $\delta$ on MLC, and similarly on FHS). Consequently, since $\gamma_t^{\mu,*}$ depends only from the local geometrical properties of the loss, this experiment demonstrates the validity of Assumption \ref{assuption:mean_calibr_cred} in guaranteeing high-quality claims injected in the model. 
\begin{table}[ht]
\centering
\setlength{\aboverulesep}{0pt}
\setlength{\belowrulesep}{0pt}
\renewcommand{\arraystretch}{1.3}
\begin{tabular}{l|rrrrrrrrr}
\toprule
\multirow{2}{*}{Dataset} & \multicolumn{9}{c}{$\delta$} \\
\cmidrule(lr){2-10}
 & 0.1 & 0.2 & 0.3 & 0.4 & 0.5 & 0.6 & 0.7 & 0.8 & 0.9 \\
\midrule
MLC & 3\% & 1\% & 11\% & 14\% & 13\% & 43\% & 47\% & 54\% & 67\% \\
FHS & 4\% & 2\% &  4\% &  9\% & 29\% & 41\% & 53\% & 52\% & 60\% \\
\bottomrule
\end{tabular}
\caption{Proportion of accepted claims satisfying
$P(A_t^{\mu}\mid V_t = \text{Accept}) \geq \gamma_t^{\mu, *}$ across $\delta$ values
for the MLC and FHS datasets.}
\label{tab:accepted_claims}
\end{table}
\paragraph{c)} We rerun the original SVIPE experiment while varying the acceptance floor $\gamma_{\min}\in\{0.1,\ldots,0.9\}$. As a consequence, for low values of $\gamma_{min}$, almost every \emph{initial claim} will be accepted, while for high values of $\gamma_{min}$ almost every claim will be rejected and the prior will become closer to the uninformative one. Each change in value of $\gamma_{min}$ is repeated $10$ times and point estimates are means over repetitions. We report the C-index, IBS and Mean Risk of each resulting prior, showing that $\gamma_t^{\mu,*}$ lies within the range of acceptance floors that is optimal in practice.\\
The C-index is maximised, and the IBS and Mean Risk minimised, for
$\gamma_{\min}\in[0.5,0.7]$ on \MLC{} and $\gamma_{\min}\in[0.4,0.7]$ on \FHS{}, ranges that
contain the respective median thresholds $\tilde\gamma^{\mu,*}$
(Figure~\ref{fig:gamma_min}). Below this range, almost all initial claims are accepted
without refinement (the claim is accepted without initializing the inner loop), and the resulting prior, while still better than the uninformative
baseline, is suboptimal. Above it, most claims are rejected and all metrics return toward the uninformative baseline. Hence $\tilde\gamma^{\mu,*}$ is predictive, in the sense that it falls within the range of acceptance floors that yields optimal performance.
\section{Discussion}
\label{sec:discussion} 
SVIPE addresses a central limitation of automated prior elicitation: while modern language
models can efficiently extract and synthesize domain knowledge from the scientific literature, the reliability of the generated information remains uncertain. We tackle this challenge by separating knowledge generation from verification and by integrating each accepted claim
through a weighted probabilistic update, where the influence of the
claim is controlled by its estimated epistemic reliability.  This
results in a prior refinement procedure that is both scalable and
auditable, while remaining grounded in Bayesian principles.
Each update to the prior can be traced back to individual claims and their associated weights, defining a principled human-in-the-loop framework where practitioners can audit the elicitation process and identify potential sources of error. This is particularly important in high-stakes applications, where controlling the provenance and reliability of prior information is critical.\\
In the current instantiation of SVIPE, the Verifier role is performed by a human clinical expert, which represents the primary bottleneck to scalability.
Automating the verification step is a natural direction for future work, though it would require additional formal guarantees on the resulting calibration. On the theoretical side, we characterised when the SVIPE elicited prior yields a Mean Risk gain over the uninformative baseline.
On the practical side, the performance gains from SVIPE may diminish at large sample sizes, particularly when the data reveal a mismatch between the population-level evidence underlying elicitation and the target cohort. In data-rich settings, the posterior is increasingly dominated by the likelihood, reducing the prior’s influence, a pattern consistent with our empirical results on the FHS dataset. Finally, the variance-reduction guarantees are derived under Gaussian constraint updates and extensions to more general cases remain open.

\acks{This work was supported by the French government through the National
Research Agency (ANR), via the 3IA C\^ote d'Azur institute (reference
ANR-23-IACL-0001), the projects FED-OPS (ANR-24-IA52-0001), TRAIN
(ANR-22-FAI1-0003) and the framework PEPR santé numerique (SSF-ML-DH). Experiments presented in this paper were carried out using the
Grid'5000 testbed, supported by a scientific interest group hosted by Inria and
including CNRS, RENATER and several universities as well as other organizations
(see \url{https://www.grid5000.fr}). The authors declare no competing interests.}

\newpage

\appendix
\setcounter{table}{0}
\renewcommand{\thetable}{S\arabic{table}}
\renewcommand{\theHtable}{S\arabic{table}}   

\setcounter{figure}{0}
\renewcommand{\thefigure}{S\arabic{figure}}
\renewcommand{\theHfigure}{S\arabic{figure}}

\section{Proofs}\label{sec:proofs}
\subsection{Proof of Theorem \ref{theo:mean_soundness}}
\label{app:proof_mean_soundness}
\MeanSoundness*

\begin{proof}
Let denote by $\mathcal{R}_{\vtheta} = \mathbb{E}_{(\mathbf{X},Y)}\left[ L(f_{\vtheta}(\mathbf{X}),Y)\right]$ the expected loss, $\vmu^{(t)} = \mathbb{E}_{\pi^{(t)}}[\vtheta]$ the mean of the prior distribution at the SVIPE iteration step $t$ and $\mathcal{R}_{\vmu^{(t)}}$ the expected loss computed at the prior mean (Mean Risk). Finally, we denote the change in Mean Risk as $\Delta \mathcal{R}_{\vmu}^{(t)} = \mathcal{R}_{\vmu^{(t+1)}} - \mathcal{R}_{\vmu^{(t)}}$.\\
We prove the theorem by induction.\\
\\
\emph{Step 1 (Conditional benefit and harm magnitudes).}
Let $A_t^\mu$ denote the event that $c_t$ is mean-correct, and associated with $\mu$, as per Definition~\ref{def:mean_correctness}. Therefore, $A_t^\mu$ is precisely the event $\Delta\mathcal{R}_{\vmu}^{(t)}\leq 0$, and $(A_t^\mu)^c$ the event $\Delta\mathcal{R}_{\vmu}^{(t)} > 0$.. Define the conditional mean-risk magnitudes
\begin{eqnarray*}
    C_t^\mu &:=& -\mathbb{E}\big[\Delta\mathcal{R}_{\vmu}^{(t)} \mid A_t^\mu,\, V_t=\mathrm{Accept}\big] \;\geq\; 0, \\
    C_t^{-\mu} &:=& \phantom{-}\mathbb{E}\big[\Delta\mathcal{R}_{\vmu}^{(t)} \mid (A_t^\mu)^c,\, V_t=\mathrm{Accept}\big] \;\geq\; 0,
\end{eqnarray*}
Thus $C_t^\mu$ is the expected per-round decrease in Mean Risk from a mean-correct accepted claim, and $C_t^{-\mu}$ the expected increase from a mean-incorrect one.\\
\\
\emph{Step 2 (Expected change conditional on acceptance).}
We define Verifier's per-round accuracy with respect to mean correctness as $\gamma_t := P(A_t^\mu \mid V_t = \mathrm{Accept})$. By the law of total expectation over $A_t^\mu$ we can state that
\begin{eqnarray}
    \mathbb{E}_{\mathcal{V}}\big[\Delta\mathcal{R}_{\vmu}^{(t)} \mid V_t = \mathrm{Accept}\big]
    &=& P(A_t^\mu\mid V_t = \mathrm{Accept})\,(-C_t^\mu) + P((A_t^\mu)^c\mid V_t = \mathrm{Accept})\,C_t^{-\mu} \nonumber\\
    &=& (1-\gamma_t)\,C_t^{-\mu} - \gamma_t\, C_t^\mu.
    \label{eq:app_exp_delta_Rmu}
\end{eqnarray}
Setting~\eqref{eq:app_exp_delta_Rmu} $\leq 0$ and solving for $\gamma_t$ yields the generalised critical threshold
\begin{equation}
    \gamma_t \;\geq\; \frac{C_t^{-\mu}}{C_t^\mu + C_t^{-\mu}} \;\overset{\triangle}{=}\; \gamma_t^{\mu,*}.
    \label{eq:app_gamma_mu_star_general}
\end{equation}
The explicit closed form of $\gamma_t^{\mu,*}$ under use cases considered in this paper is provided in Appendix~\ref{app:derivation_gamma}.\\
\\
\emph{Step 3 (Calibration implies non-increase).}
Under Assumption~\ref{assuption:mean_calibr_cred}, $\gamma_t \geq \gamma_{\min} \geq \gamma_t^{\mu,*}$ for every $t$. Hence
\begin{equation}
    (1-\gamma_t)C_t^{-\mu} - \gamma_t C_t^\mu
    = C_t^{-\mu} - \gamma_t(C_t^\mu + C_t^{-\mu})
    \;\leq\; C_t^{-\mu} - \gamma_t^{\mu,*}(C_t^\mu + C_t^{-\mu}) = 0,
    \label{eq:app_calibration_step}
\end{equation}
so that $\mathbb{E}_{\mathcal{V}}\big[\Delta\mathcal{R}^{(t)} \mid V_t=\mathrm{Accept}\big] \leq 0$.\\
\\
\emph{Step 4 (Induction).}
\begin{itemize}
    \item \emph{Base case.} $\vmu^{(t+1)}$ is deterministic and independent of the Verifier, so $\mathbb{E}_{\mathcal{V}}[\mathcal{R}_{\vmu^{(0)}}] = \mathcal{R}_{\vmu^{(0)}}$.
    \item \emph{Inductive step.} Assume $\mathbb{E}_{\mathcal{V}}[\mathcal{R}_{\vmu^{(t)}}] \leq \mathbb{E}_{\mathcal{V}}[\mathcal{R}_{\vmu^{(t+1)}}]$. By the law of total expectation,
    \begin{eqnarray*}
        \mathbb{E}_{\mathcal{V}}\left[\mathcal{R}_{\vmu^{(t+1)}}\right]
        &=& p(V_{t+1}=\mathrm{Accept})\,\mathbb{E}_{\mathcal{V}}\left[\mathcal{R}_{\vmu^{(t+1)}} \mid V_{t+1}=\mathrm{Accept}\right] \nonumber\\
        &+& p(V_{t+1}=\mathrm{Reject})\,\mathbb{E}_{\mathcal{V}}\left[\mathcal{R}_{\vmu^{(t+1)}} \mid V_{t+1}=\mathrm{Reject}\right].
    \end{eqnarray*}
    On rejection, $\pi^{(t+1)}=\pi^{(t)}$ and hence $\vmu^{(t+1)}=\vmu^{(t)}$, so 
    \begin{equation*}
        \mathbb{E}_{\mathcal{V}}[\mathcal{R}_{\vmu^{(t+1)}} \mid V_{t+1}=\mathrm{Reject}] = \mathbb{E}_{\mathcal{V}}[\mathcal{R}_{\vmu^{(t)}}]. 
    \end{equation*}
    On acceptance, by step 3,
    \begin{equation*}
        \mathbb{E}_{\mathcal{V}}\left[\mathcal{R}_{\vmu^{(t+1)}} \mid V_{t+1}=\mathrm{Accept}\right]
        = \mathbb{E}_{\mathcal{V}}\left[\mathcal{R}_{\vmu^{(t)}}\right] + \mathbb{E}_{\mathcal{V}}\left[\Delta\mathcal{R}_{\mu}^{(t+1)} \mid V_{t+1}=\mathrm{Accept}\right]
        \;\leq\; \mathbb{E}_{\mathcal{V}}\left[\mathcal{R}_{\vmu^{(t)}}\right].
    \end{equation*}
    Combining both cases, $\mathbb{E}_{\mathcal{V}}\left[\mathcal{R}_{\vmu^{(t+1)}}\right] \leq \mathbb{E}_{\mathcal{V}}\left[\mathcal{R}_{\vmu^{(t)}}\right]$.
\end{itemize}
By induction over $t=0,1,\ldots,n-1$:
\begin{equation*}
    \mathbb{E}_{\mathcal{V}}\left[\mathcal{R}_{\vmu^{(t+1)}}\right]\leq \mathbb{E}_{\mathcal{V}}\left[\mathcal{R}_{\vmu^{(t)}}\right] \leq \ldots \leq \mathbb{E}_{\mathcal{V}}\left[\mathcal{R}_{\vmu^{(t+1)}}\right] = \mathcal{R}_{\vmu^{(t+1)}}.
\end{equation*}
\end{proof}

\subsection{Proof of Theorem \ref{theo:soundness}}
\label{app:proof soundness}
\CovarianceSoundness*
\begin{proof}
    Let's denote by $\mathcal{R}_{\vtheta} = \mathbb{E}_{(\mathbf{X},Y)}\left[ L(f_{\vtheta}(\mathbf{X},Y))\right]$ the expected loss. We write $\mathcal{R}(\pi) = \mathbb{E}_{\vtheta\sim\pi}[\mathcal{R}_{\vtheta}]$ and prove that $\mathbb{E}_\mathcal{V}[\mathcal{R}(\pi^{(n)})]\leq \mathcal{R}(\pi^{(0)})$.\\
    We first note that 
    \begin{eqnarray*}
        \mathcal{R}(\pi^{(t)}) &=& \int_{\theta} \frac{\pi^{(t-1)}\phi_{c_t}^{\gamma_t}}{Z_t} \mathcal{R}_{\vtheta} d\vtheta \\
        &=& \frac{\mathbb{E}_{\pi^{(t-1)}}\left[ \phi_{c_t}^{\gamma_t}\mathcal{R}_{\vtheta} \right]}{Z_t} \\
         &=& \frac{\mathbb{E}_{\pi^{(t-1)}}\left[ \phi_{c_t}^{\gamma_t} \right]\mathbb{E}_{\pi^{(t-1)}}\left[ \mathcal{R}_{\vtheta} \right] + \mathrm{Cov}_{\pi^{(t-1)}}\left(\phi_{c_t}^{\gamma_t}, \mathcal{R}_{\vtheta}\right)}{Z_t} \\
         &=& \mathbb{E}_{\pi^{(t-1)}}\left[ \mathcal{R}_{\vtheta}  \right] + \frac{\mathrm{Cov}_{\pi^{(t-1)}}\left(\phi_{c_t}^{\gamma_t}, \mathcal{R}_{\vtheta}\right)}{Z_t},
    \end{eqnarray*}
    from which we obtain
    \begin{eqnarray*}\label{eqn:cov_calculation}
    \Delta\mathcal{R}^{(t)} = \mathcal{R}(\pi^{(t)}) - \mathcal{R}(\pi^{(t-1)}) &=& \frac{\mathrm{Cov}_{\pi^{(t-1)}}\left(\phi_{c_t}^{\gamma_t}, \mathcal{R}_{\vtheta}\right)}{Z_t},
    \end{eqnarray*}
    where $Z_t = \mathbb{E}_{\pi^{(t-1)}}\left[\phi_{c_t}^{\gamma_t}\right] > 0$.
    Let's now introduce the \emph{conditional covariance magnitudes} 
    \begin{eqnarray*}
        C_t &=& -\frac{\mathbb{E}\left[\mathrm{Cov}_{\pi^{(t-1)}}\left(\phi_{c_t}^{\gamma_t}, \mathcal{R}_{\vtheta}|A_t, V_t = \mathrm{Accept}\right)\right]}{Z_t} \geq 0, \\
        C_t^- &=& \frac{\mathbb{E}\left[\mathrm{Cov}_{\pi^{(t-1)}}\left(\phi_{c_t}^{\gamma_t}, \mathcal{R}_{\vtheta}|A_t^c, V_t = \mathrm{Accept}\right)\right]}{Z_t} \geq 0.
    \end{eqnarray*} 
    By definition \ref{def:correctness}, $C_t \geq 0$ measures the expected per-round risk improvement from a correct accepted claim, while $C_t^-$ measures the expected worsening from an incorrect one.\\
    We have 
    \begin{eqnarray}
        \mathbb{E}_{\mathcal{V}}\left[ \Delta\mathcal{R}^{(t)}  | V_t = \textrm{Accept}\right] &=& P(A_t | V_t = \textrm{Accept}) (-C_t) \\ 
        &+& P(A_t^c | V_t = \textrm{Accept}) C_t^-\\
        &=& (1-\gamma_t) C_t^- - \gamma_t C_t,\label{eq:exp_delta_R}
    \end{eqnarray}
    where $\gamma_t = P(A_t | V_t = \textrm{Accept})$ is the Verifier per-round accuracy. Setting $(\eqref{eq:exp_delta_R})\leq 0$ we obtain the condition:
    \begin{eqnarray}\label{eq:gamma_star}
        \gamma_t\geq\frac{C_t^-}{C_t+C_t^-} \overset{\triangle}{=} \gamma_t^*. 
    \end{eqnarray}
    The parameter $\gamma_t^*$ is the \emph{generalised critical threshold}: the minimum Verifier accuracy needed to guarantee expected risk non-increase at round $t$. See Appendix \ref{app:derivation_gamma} for explicit computation of $\gamma_t^*$.
    Under the calibration assumption, based on covariance correctness, we obtain:
    \begin{eqnarray*}
        (1-\gamma_t)C_t^- - \gamma_t C_t &=&  C_t^- - \gamma_t (C_t + C_t^-) \leq C_t^- - \gamma_t^* (C_t + C_t^-) = 0,
    \end{eqnarray*}
    hence  $\mathbb{E}_{\mathcal{V}}\left[ \Delta\mathcal{R}  | V_t = \textrm{Accept}\right]\leq 0$.\\
    \\
    We now conclude the proof by induction.
    \begin{itemize}
        \item{\emph{Base case}.} We first note that  $\mathbb{E}_{\mathcal{V}}\left[\mathcal{R}(\pi^{(0)}) \right] = \mathcal{R}(\pi^{(0)})$, since $\pi^{(0)}$ is deterministic and does not depend on the Verifier. 
        \item{\emph{Inductive step}.} Assuming that $\mathbb{E}_{\mathcal{V}}\left[\mathcal{R}(\pi^{(t)}) \right] \leq \mathbb{E}_{\mathcal{V}}\left[\mathcal{R}(\pi^{(0)}) \right]$, we show that $\mathbb{E}_{\mathcal{V}}\left[\mathcal{R}(\pi^{(t+1)}) \right] \leq \mathbb{E}_{\mathcal{V}}\left[\mathcal{R}(\pi^{(t)}) \right]$.
    
    By the law of total expectation we have 
    \begin{eqnarray*}
        \mathbb{E}_{\mathcal{V}}\left[\mathcal{R}(\pi^{(t+1)}) \right] 
        &=& p(V_{t+1} = \mathrm{Accept})\mathbb{E}_{\mathcal{V}}\left[\mathcal{R}(\pi^{(t+1)}) | V_{t+1} = \mathrm{Accept}\right] \\
        &+& p(V_{t+1} = \mathrm{Reject})\mathbb{E}_{\mathcal{V}}\left[\mathcal{R}(\pi^{(t+1)}) | V_{t+1} = \mathrm{Reject}\right].
    \end{eqnarray*}
    We note $\mathbb{E}_{\mathcal{V}}\left[\mathcal{R}(\pi^{(t+1)}) | V_{t+1} = \mathrm{Reject}\right] = \mathbb{E}_{\mathcal{V}}\left[\mathcal{R}(\pi^{(t)})\right]$, since in this case $\pi^{(t+1)} = \pi^{(t)}$. Moreover, if $V_{t+1} = \mathrm{Accept}$ we have  
    \begin{eqnarray*}
        \mathbb{E}_{\mathcal{V}}\left[\mathcal{R}(\pi^{(t+1)}) | V_{t+1} = \textrm{Accept}\right] &=& \mathbb{E}_{\mathcal{V}}\left[\mathcal{R}(\pi^{(t)})\right] + \mathbb{E}_{\mathcal{V}}\left[\Delta\mathcal{R}^{(t+1)} | V_{t+1} = \textrm{Accept}\right] \\
        &\leq& \mathcal{R}(\pi^{(t)}).\\
    \end{eqnarray*}
    \end{itemize}
    By induction over $t=0,1,\ldots,n-1$, we prove the theorem:
    \begin{eqnarray*}
        \mathbb{E}_{\mathcal{V}}\left[\mathcal{R}(\pi^{(t+1)})\right]\leq \mathbb{E}_{\mathcal{V}}\left[\mathcal{R}(\pi^{(t)})\right] \leq \ldots \leq \mathbb{E}_{\mathcal{V}}\left[\mathcal{R}(\pi^{(0)}\right] = \mathcal{R}(\pi^{(0)}).
        \end{eqnarray*}
\end{proof}

\subsection{Proofs for Section~\ref{sec:mean-risk-efficiency}}
\label{app:mean-risk-proofs}

\RPostExpansion*

\begin{proof}
We first start the proof by defining an analytical form for $\mathbb{E}[\vmu^{(n)}_\text{post}]$ and $\mathrm{Cov}(\vmu^{(n)}_\text{post})$. Then, we use this information to develop the second-order expansion of $\mathcal{R}$ around $\vtheta^{\star}$.\\
Write~\eqref{eq:postmean} as
\(
  \vmu^{(n)}_\text{post} = \underbrace{A_{n}^{-1}\Sigma^{-1}\mu}_{\text{fixed}} +
  A_{n}^{-1}J_{n}\hat{\vtheta}_{n}.
\)
Only $\hat{\vtheta}_{n}$ depends from the data.
\paragraph{Bias.}
Taking expectations and using $\mathbb{E}[\hat{\vtheta}_{n}]=\vtheta^{\star}$,
\begin{align*}
  \mathbb{E}[\vmu^{(n)}_\text{post}]-\vtheta^{\star}
  &= A_{n}^{-1}\!\left(\Sigma^{-1}\vmu^{(t)}+J_{n}\vtheta^{\star}\right)-\vtheta^{\star} \\
  &= A_{n}^{-1}\!\left(\Sigma^{-1}\vmu^{(t)}+J_{n}\vtheta^{\star}\right)
     - A_{n}^{-1}(\Sigma^{-1}+J_{n})\vtheta^{\star}\\
  &= A_{n}^{-1}\Sigma^{-1}\bigl(\vmu^{(t)}-\vtheta^{\star}\bigr).
\end{align*}
\paragraph{Covariance.}
Since the fixed part contributes nothing to the covariance,
\[
  \mathrm{Cov}(\vmu^{(n)}_\text{post})
  \;=\; (A_{n}^{-1}J_{n})\,\mathrm{Cov}(\hat{\vtheta}_{n})\,(A_{n}^{-1}J_{n})^{\top}.
\]
Substituting the standard result $\mathrm{Cov}(\hat{\vtheta}_{n})=J_{n}^{-1}$ and using
symmetry of $A_{n}^{-1}$,
\[
  \mathrm{Cov}(\vmu^{(n)}_\text{post})
  \;=\; A_{n}^{-1}J_{n}\cdot J_{n}^{-1}\cdot J_{n}A_{n}^{-1}
  \;=\; A_{n}^{-1}J_{n}A_{n}^{-1}.
\]
\paragraph{Expected risk.}
Since $\vtheta^{\star}$ is the optimum of $\mathcal{R}$, we have $\nabla\mathcal{R}(\vtheta^{\star}) = 0$, and the second-order expansion of $\mathcal{R}$ around $\vtheta^{\star}$ gives, with $H = \nabla^2\mathcal{R}(\vtheta^\star)$,
\[
  \mathcal{R}(\vmu^{(n)}_\text{post}) - \mathcal{R}(\vtheta^{\star})
  \approx \tfrac12\big(\vmu^{(n)}_\text{post} - \vtheta^{\star}\big)^{\top} H \big(\vmu^{(n)}_\text{post} - \vtheta^{\star}\big).
\]
Write $\vmu^{(n)}_\text{post} - \vtheta^{\star} = b_n + \boldsymbol{\varepsilon}_n$, where $\boldsymbol{\varepsilon}_n := \vmu^{(n)}_\text{post} - \mathbb{E}[\vmu^{(n)}_\text{post}]$ has zero mean and covariance $\mathrm{Cov}(\vmu^{(n)}_\text{post})$. Expanding the quadratic form,
\[
  \big(b_n + \boldsymbol{\varepsilon}_n\big)^{\top} H \big(b_n + \boldsymbol{\varepsilon}_n\big)
  = b_n^{\top} H\, b_n
  + 2\,b_n^{\top} H\, \boldsymbol{\varepsilon}_n
  + \boldsymbol{\varepsilon}_n^{\top} H\, \boldsymbol{\varepsilon}_n .
\]
Taking expectations, the cross term vanishes since $\mathbb{E}[\boldsymbol{\varepsilon}_n] = 0$, while, since a scalar equals its trace and the trace is cyclic,
\[
  \mathbb{E}\big[\boldsymbol{\varepsilon}_n^{\top} H\, \boldsymbol{\varepsilon}_n\big]
  = \mathbb{E}\big[\mathrm{Tr}\big(H\,\boldsymbol{\varepsilon}_n\boldsymbol{\varepsilon}_n^{\top}\big)\big]
  = \mathrm{Tr}\big(H\,\mathrm{Cov}(\vmu^{(n)}_\text{post})\big).
\]
Therefore
\[
  \mathbb{E}\big[\mathcal{R}(\vmu^{(n)}_\text{post})\big] - \mathcal{R}(\vtheta^{\star})
  \approx \tfrac12\,b_n^{\top} H\, b_n
  + \tfrac12\,\mathrm{Tr}\big(H\,\mathrm{Cov}(\vmu^{(n)}_\text{post})\big).
\]
\end{proof}
\thmVBound*
\begin{proof}
We establish~\eqref{eq:var-bound} in two steps, then prove strict monotonicity.

\paragraph{Step~1 (Löwner bound on the covariance \cite{horn1985matrix}).}
Since $A_{n}=\Sigma^{-1}+J_{n}$ with $\Sigma^{-1}\succeq 0$, the data supply only part of the
total precision: $J_{n}\preceq A_{n}$.  Multiplying this inequality on both sides by
$A_{n}^{-1}$ gives
\begin{equation}
  \mathrm{Cov}(\vmu^{(n)}_\text{post}) \;=\; A_{n}^{-1}J_{n}A_{n}^{-1}
  \;\preceq\; A_{n}^{-1}A_{n}A_{n}^{-1} \;=\; A_{n}^{-1}.
\label{eq:cov-loewner}
\end{equation}

\paragraph{Step~2 (Pass to the trace).}
For any $H\succeq 0$, if $B\preceq C$ then $\mathrm{Tr}(HB)\leq\mathrm{Tr}(HC)$,
since $\mathrm{Tr}(H(C-B))=\mathrm{Tr}(H^{1/2}(C-B)H^{1/2})\geq 0$.  Applying this
to~\eqref{eq:cov-loewner} with $B=\mathrm{Cov}(\vmu^{(n)}_\text{post})$ and $C=A_{n}^{-1}$
gives~\eqref{eq:var-bound}.

\paragraph{Strict monotonicity.}
For any $\varepsilon>0$ and unit vector $v$, adding $\varepsilon vv^{\top}$ to $A_{n}$
strictly increases every eigenvalue of $A_{n}$, hence strictly decreases every
eigenvalue of $A_{n}^{-1}$.  Since $H\succ 0$, the trace
$\mathrm{Tr}(H A_{n}^{-1})=\sum_{i}\Sigma^{-1}_{i}(H^{1/2}A_{n}^{-1}H^{1/2})$ strictly
decreases.  Any elicited claim adds a rank-one positive-semidefinite term to $\Sigma^{-1}$,
hence to $A_{n}$; any additional observation increases $J_{n}$; both strictly lower
$V(A_{n})$.
\end{proof}

\propMREff*
\begin{proof}
Fixing a target value of $V(A_{n})$ fixes a target total precision $A^{\star}$, because
$V(A)=\tfrac{1}{2}\mathrm{Tr}(HA^{-1})$ is strictly decreasing in $A$.  Under
$J_{n}=n\bar{J}$:
\begin{itemize}
  \item The \emph{baseline} prior $\pi^{(0)}=\mathcal{N}(\vmu^{(0)},\vsigma I_{p})$ and the precision $\Sigma^{(0) \ -1}=\sigma I_{p}$; its total precision is $A_{n}^{(0)}=\vsigma I_{p}+n_{0}\bar{J}$.
        It reaches $A^{\star}$ when $\vsigma I_{p}+n_{0}\bar{J}=A^{\star}$.
  \item The \emph{SVIPE} prior has precision $\Sigma^{-1}=\vsigma I_{p}+\widetilde{\Lambda}$ and the posterior precision is $A_{n}=\vsigma I_{p}+\widetilde{\Lambda}+n_{n}\bar{J}$. It reaches $A^{\star}$ when $\vsigma I_{p}+\widetilde{\Lambda}+n_{n}\bar{J}=A^{\star}$.
\end{itemize}
Subtracting the two equations cancels both $\vsigma I_{p}$ and $A^{\star}$, giving
$(n_{0}-n_{n})\bar{J}=\widetilde{\Lambda}$, i.e.,
$n_{0}-n_{n}=\bar{J}^{-1}\widetilde{\Lambda}$.
Non-negativity follows because
$\widetilde{\Lambda}=\sum_{t}(\gamma_{t}/\tau_{c_{t}}^{2})\,e_{i_{t}}e_{i_{t}}^{\top}$
is a sum of positive-semidefinite rank-one matrices.  Reading the $i$-th diagonal entry,
using $\tilde{\tau}_{t}^{2}=\tau_{c_{t}}^{2}/\gamma_{t}$, gives~\eqref{eq:nprior}.
\end{proof}

\subsection{Proof of Theorem \ref{theo:capacity_based_termination}}
\begin{theorem}[Expected information gain; \citealp{lindley1956measure}]
\label{thm:lindley}
Let $\vtheta$ have prior density $p(\vtheta)$ and let $\mathbf{X} \mid \vtheta$ have
density $p(x \mid \vtheta)$, with prior predictive
$p(x) = \int p(x \mid \vtheta)\, p(\vtheta)\, d\vtheta$. Then
\[
  \mathbb{E}_{\mathbf{X} \sim p(x)}\!\left[
    \operatorname{KL}\!\bigl(p(\vtheta \mid \mathbf{X}) \,\|\, p(\vtheta)\bigr)
  \right]
  \;=\; I(\vtheta;\, \mathbf{X}).
\]
\end{theorem}
\begin{lemma}[EIG as conditional mutual information]
\label{lem:eig_mi}
The EIG admits the equivalent representation:
\begin{equation*}
  \operatorname{EIG}(q_t) \;=\; I(\vtheta;\, W_t \mid \mathcal{F}_{t-1}).
  \label{eq:eig_mi}
\end{equation*}
\end{lemma}
\begin{proof}
Recall that $W_t = (c_t, V_t)$ denotes the round-$t$ transcript (Expert claim and Verifier verdict), so that $\mathcal{F}_{t} = \sigma(W_{1:t})$. Throughout, we condition on $\mathcal{F}_{t-1}$.\\
We apply Theorem~\ref{thm:lindley} with $\mathbf{X} = W_t$ and conditioning on $\mathcal{F}_{t-1}$.\\
In this case, the prior is $\pi^{(t-1)}(\vtheta) = p(\vtheta \mid \mathcal{F}_{t-1})$, the posterior is $\pi^{(t)}(\vtheta) = p(\vtheta \mid \mathcal{F}_{t-1}, W_t) = p(\vtheta \mid \mathcal{F}_{t})$ and the marginal on $W_t$
\begin{equation*}
    p_t(w) \;=\; \int p(w \mid \vtheta, \mathcal{F}_{t-1})\
  \pi^{(t-1)}(\vtheta)d\vtheta \;=\; \int p(w \mid \vtheta, \mathcal{F}_{t-1})\
  p(\vtheta \mid \mathcal{F}_{t-1}) d\vtheta \;=\; p_t(w \mid \mathcal{F}_{t-1}).
\end{equation*}\\
Therefore, the theorem derive from
\begin{equation*}
  \mathbb{E}_{W_t \sim p_t}\!\left[
    \operatorname{KL}\!\bigl(p(\vtheta \mid W_t, \mathcal{F}_{t-1})
    \,\|\, p(\vtheta \mid \mathcal{F}_{t-1})\bigr)
  \right]
  \;=\;
  \mathbb{E}\!\left[
    \operatorname{KL}\!\bigl(\pi^{(t)} \,\|\, \pi^{(t-1)}\bigr)
    \;\middle|\; \mathcal{F}_{t-1}
  \right]
  \;=\;
  I(\vtheta;\, W_t \mid \mathcal{F}_{t-1}).
\end{equation*}
\end{proof}
\CBITheoreticTermination*
\begin{proof}
By the chain rule for mutual information, for any deterministic horizon $T$:
\begin{eqnarray}
  I(\vtheta;\, W_{1:T})
  &=& \sum_{t=1}^{T} I(\vtheta;\, W_t \mid W_{1:t-1}) \\
  &=& \sum_{t=1}^{T} I(\vtheta;\, W_t \mid \mathcal{F}_{t-1}) \\
  &=& \sum_{t=1}^{T} \operatorname{EIG}(q_t),
  \label{eq:chain_rule}
\end{eqnarray}
where the final equality uses Lemma~\ref{lem:eig_mi}.\\
\\
We evaluate ~\eqref{eq:chain_rule} at the random horizon $n$ via the
indicator representation:
\begin{eqnarray*}
  I(\vtheta;\, W_{1:n})
  &=& \sum_{t=1}^{\infty} \operatorname{EIG}(q_t)\cdot\mathbf{1}[t \leq n],
  \label{eq:chain_stopping}
\end{eqnarray*}
and take expectations and apply monotone convergence:
\begin{eqnarray*}
  \mathbb{E}\bigl[I(\vtheta;\, W_{1:n})\bigr]
  \ &=&\sum_{t=1}^{\infty}
    \mathbb{E}\bigl[\operatorname{EIG}(q_t)\cdot\mathbf{1}[t \leq n]\bigr].
  \label{eq:expect_chain}
\end{eqnarray*}
By the stopping rule, $\operatorname{EIG}(q_t) > \varepsilon$ whenever
$t \leq n$ (i.e.\ the loop has not yet stopped).  Therefore:
\begin{equation}
  \mathbb{E}\bigl[I(\vtheta;\, W_{1:n})\bigr]
  \geq \sum_{t=1}^{\infty} \varepsilon\cdot\mathbb{P}(t \leq n)
  = \varepsilon\cdot\mathbb{E}[n].
  \label{eq:eig_lower}
\end{equation}
By the monotonicity of mutual information in the second argument:
\begin{equation}
  I(\vtheta;\, W_{1:n}) \leq I(\vtheta;\, W_{1:\infty}) \leq \mathcal{C},
  \label{eq:capacity_step}
\end{equation}
using Assumption \ref{assumption:finite_capacity}.  Combining~\eqref{eq:eig_lower}
and~\eqref{eq:capacity_step}:
\[
  \varepsilon\cdot\mathbb{E}[n]
  \;\leq\; \mathbb{E}\bigl[I(\vtheta;\, W_{1:n})\bigr]
  \;\leq\; \mathcal{C}.
\]
Dividing by $\varepsilon > 0$ gives $\mathbb{E}[n] \leq \mathcal{C}/\varepsilon$. We conclude by observing that $\mathbb{E}[n] < \infty$ implies $\mathbb{P}(n = \infty) = 0$, hence $n < \infty$ almost surely.   
\end{proof}

\subsection{Inner Loop Termination}
\label{app:inner_termination}

The inner loop operates on a single claim $c_t$, iteratively retrieving
evidence units to refine the claim and update its confidence score
$\gamma_t^{(k)}\in[0,1]$. Unlike the outer loop (which explores new
knowledge propositions), the inner loop seeks to resolve a \emph{single}
claim by driving $\gamma_t^{(k)}$ above an acceptance threshold or below
a rejection threshold. We provide three termination results: a
deterministic bound under finite evidence, a drift-based expected bound,
and an information-theoretic bound.

\paragraph{Inner-loop protocol.}
Let $\gamma_t^{(0)}$ be the initial confidence for claim $c_t$. At each
inner iteration $k\ge 0$, an evidence retrieval mechanism returns an
evidence unit $e_{t,k}$ and the Verifier updates the confidence score via
\begin{equation}
  \gamma_t^{(k+1)} \;=\; \Pi_{[0,1]}\!\left(\gamma_t^{(k)} + \xi_{t,k}\right),
  \label{eq:gamma_update_inner}
\end{equation}
where $\xi_{t,k}\in\mathbb{R}$ is the confidence increment induced by
$e_{t,k}$, and $\Pi_{[0,1]}$ denotes projection onto $[0,1]$.\\
\\
The inner loop terminates at the stopping time
\begin{equation*}
  k_{\mathrm{stop}}
  \;\overset{\triangle}{=}\;
  \inf\left\{
    k\ge 0:
    \gamma_t^{(k)} \ge \gamma_{\min}
    \;\;\text{or}\;\;
    k \ge k_{\max}
  \right\}.
\end{equation*}
At termination, the verdict is defined as
\[
V_t =
\begin{cases}
\textsc{Accept}, & \gamma_t^{(k_{\mathrm{stop}})} \ge \gamma_{\min},\\
\textsc{Reject}, & \gamma_t^{(k_{\mathrm{stop}})} < \gamma_{\min}\quad \textrm{and}\quad k_{\mathrm{stop}} = k_{\max}.
\end{cases}
\]

\paragraph{Assumptions.}
We introduce three groups of assumptions of increasing strength.

\begin{enumerate}
  \item \textbf{(Finite evidence base.)}
  \label{ass:1}
    For each query $q_t$, the set of relevant evidence units is finite:
    \[
      |\mathcal{E}_t|
      \overset{\triangle}{=}
      \left|\left\{
        e \in \mathcal{D}_E : e \text{ is relevant to } q_t
      \right\}\right|
      < \infty.
    \]

  \item \textbf{(Non-redundant retrieval.)}
  \label{ass:2}
    Evidence units are never retrieved twice:
    \[
      e_{t,k} \notin \{e_{t,0},\ldots,e_{t,k-1}\}
      \qquad \forall k\ge 1.
    \]

  \item \textbf{(Bounded increments.)}
  \label{ass:3}
    The increments are almost surely bounded:
    \[
      |\xi_{t,k}| \le \xi_{\max} < \infty
      \qquad \forall k.
    \]

  \item \textbf{(Positive drift toward a terminal decision.)}
  \label{ass:4}
    There exists $\delta>0$ such that whenever the process is undecided,
    i.e. $\gamma_t^{(k)} < \gamma_{\min}$,
    \[
      \mathbb{E}\!\left[\xi_{t,k}\mid \mathcal{F}_{t,k}\right]
      \ge \delta,
    \]
    where $\mathcal{F}_{t,k}=\sigma(e_{t,0},\ldots,e_{t,k})$ is the
    filtration induced by retrieved evidence.
\end{enumerate}

\noindent The inner loop is initiated only when
$\gamma_t^{(0)} <\gamma_{\min}$, otherwise it
terminates immediately and the claim is accepted at $k=0$.

\subsubsection{Deterministic termination under finite evidence}

\begin{proposition}[Deterministic termination]
\label{prop:inner_deterministic_clean}
Under Assumptions \ref{ass:1}--\ref{ass:2}, the inner loop halts after at
most $\min(|\mathcal{E}_t|,k_{\max})$ evidence retrieval steps almost
surely.
\end{proposition}

\begin{proof}
By Assumption~\ref{ass:2}, each inner iteration retrieves a distinct evidence unit
from the finite set $\mathcal{E}_t$. Since $|\mathcal{E}_t|<\infty$ by
Assumption~\ref{ass:1}, after at most $|\mathcal{E}_t|$ steps no further evidence
can be retrieved. Additionally, the hard budget $k_{\max}$ enforces
termination no later than step $k_{\max}$. Hence the inner loop halts
after at most $\min(|\mathcal{E}_t|,k_{\max})$ iterations almost surely.
\end{proof}

\subsubsection{Expected termination under positive drift}
We now provide an expected stopping-time bound under a drift condition.
This result is an instance of the \emph{additive drift theorem}.
\begin{theorem}[Additive drift theorem;
  {\citealp{kotzing2019first}}]
\label{thm:kk-variable-drift}
Let $(X_t)_{t\in\mathbb{N}}$ be a random process over $\mathbb{R}$, let
$x_{\min} > 0$, and let $T \triangleq \inf\{t \mid X_t < x_{\min}\}$. Let $D$
denote the smallest real interval that contains at least all values
$x \ge x_{\min}$ that, for all $t \le T$, any $X_t$ can take. Suppose that
\begin{enumerate}
  \item $X_0 \ge x_{\min}$ and, for all $t \le T$, $X_t \ge 0$;
  \item there is a monotonically increasing function $h\colon D \to \mathbb{R}^+$
        such that, for all $t < T$,
        \[
          X_t - \mathbb{E}\!\left[X_{t+1} \mid X_0, \dots, X_t\right] \ge h(X_t).
        \]
\end{enumerate}
Then
\[
  \mathbb{E}[T \mid X_0] \le \frac{x_{\min}}{h(x_{\min})}
  + \int_{x_{\min}}^{X_0} \frac{1}{h(z)}\,\mathrm{d}z .
\]
\end{theorem}

\begin{proposition}[Expected termination under drift]
\label{prop:inner_expected_clean}
Assume \ref{ass:3}--\ref{ass:4}. Let
\[
d_k \overset{\triangle}{=} \gamma_{\min}-\gamma_t^{(k)},
\]
denote the remaining acceptance gap. Then the expected stopping time
satisfies
\begin{equation*}
  \mathbb{E}[k_{\mathrm{stop}}]
  \;\le\;
  \frac{\gamma_{\min}-\gamma_t^{(0)}+\xi_{\max}}{\delta}.
  \label{eq:inner_expected_clean}
\end{equation*}
\end{proposition}

\begin{proof}
Consider the process $d_k=\gamma_{\min}-\gamma_t^{(k)}$. While the inner
loop remains undecided, we have $\gamma_t^{(k)}<\gamma_{\min}$ and thus
$d_k>0$. From the update rule \eqref{eq:gamma_update_inner} and the fact
that projection onto $[0,1]$ cannot decrease $\gamma_t^{(k)}$ when
$\xi_{t,k}\ge 0$ in expectation, we obtain
\[
d_{k+1}
=
\gamma_{\min}-\gamma_t^{(k+1)}
\le
\gamma_{\min}-(\gamma_t^{(k)}+\xi_{t,k})
=
d_k-\xi_{t,k}.
\]
Taking conditional expectation given $\mathcal{F}_{t,k}$ and applying the
drift assumption \ref{ass:4} gives
\[
\mathbb{E}[d_{k+1}\mid \mathcal{F}_{t,k}]
\le
d_k-\delta.
\]
Thus $(d_k)$ decreases by at least $\delta$ in conditional expectation at
each undecided step. Since the increments are bounded by $|\xi_{t,k}|\le
\xi_{\max}$, the process may overshoot the boundary by at most
$\xi_{\max}$ at the final step.\\
We can apply additive drift theorem: let $X_k \triangleq d_k + \xi_{\max}$ and $x_{\min} \triangleq \xi_{\max}$.
Before stopping $X_k > x_{\min}$, and at the stopping step
$X_{k_{\mathrm{stop}}} \ge 0$ by Assumption~\ref{ass:3}.
Applying \citet{kotzing2019first} with constant drift function
$h \equiv \delta$ gives
$\mathbb{E}[k_{\mathrm{stop}}] \le x_{\min}/\delta + (X_0 - x_{\min})/\delta
= (d_0 + \xi_{\max})/\delta$.
\[
\mathbb{E}[k_{\mathrm{stop}}]
\le
\frac{d_0+\xi_{\max}}{\delta}
=
\frac{\gamma_{\min}-\gamma_t^{(0)}+\xi_{\max}}{\delta}.
\]
\end{proof}

\subsubsection{Information-theoretic termination}
We now give an alternative termination bound based on the information
capacity of the evidence base.
\EIGInnerLoop*
\begin{proof}
By the chain rule for mutual information,
\[
I(\gamma_t^{\mu,*}; e_{t,0},\ldots,e_{t,k})
=
\sum_{j=0}^k
I(\gamma_t^{\mu,*}; e_{t,j}\mid e_{t,0},\ldots,e_{t,j-1})
=
\sum_{j=0}^k \mathrm{EIG}_{\mathrm{inner}}(j).
\]
Evaluating at the stopping time and using the indicator representation,
\[
\mathbb{E}\!\left[I(\gamma_t^{\mu,*}; e_{t,0:k_{\mathrm{stop}}})\right]
=
\sum_{j=0}^{\infty}
\mathbb{E}\!\left[
  \mathrm{EIG}_{\mathrm{inner}}(j)\,\mathbf{1}\{j\le k_{\mathrm{stop}}\}
\right].
\]
By the stopping rule, $\mathrm{EIG}_{\mathrm{inner}}(j)>
\varepsilon_{\mathrm{inner}}$ whenever $j\le k_{\mathrm{stop}}$, hence
\[
\mathbb{E}\!\left[I(\gamma_t^{\mu,*}; e_{t,0:k_{\mathrm{stop}}})\right]
\ge
\varepsilon_{\mathrm{inner}}\cdot \mathbb{E}[k_{\mathrm{stop}}].
\]
By data processing,
$I(\gamma_t^{\mu,*}; e_{t,0:k_{\mathrm{stop}}})
\le
I(\gamma_t^{\mu,*};\mathcal{E}_t)\le \mathcal{C}_{\mathrm{inner}}$.
Combining yields
\[
\varepsilon_{\mathrm{inner}}\cdot \mathbb{E}[k_{\mathrm{stop}}]
\le
\mathcal{C}_{\mathrm{inner}},
\]
which proves \eqref{eq:inner_it_clean}.
\end{proof}

\subsection{Proof of Theorem \ref{theo:variance_reduction}}

\begin{lemma}[Loewner Order under Gaussian Constraint Updates]\label{lemma:loewner} 
Under the Gaussian constraint update:
\begin{eqnarray*}
    \Sigma^{(t+1)}\preceq \Sigma^{(t)}\qquad\text{in the Loewner order},
\end{eqnarray*}
i.e. $\Sigma^{(t)}-\Sigma^{(t+1)}$ is positive semidefinite. This holds
\begin{enumerate}
    \item for every accepted round,
    \item unconditionally of the Verifier's verdict,
    \item without any assumption on the calibration of the Verifier or the correctness of the accepted claims.
\end{enumerate}
\end{lemma}
\begin{proof}
    By the Gaussian update rule of Appendix \ref{app:gaussian_update}:
\begin{eqnarray*}
    \left(\Sigma^{(t+1)}\right)^{-1} - \left(\Sigma^{(t)}\right)^{-1} = \frac{1}{\tilde{\tau}^2}\mathbf{e}_i\mathbf{e}_i^T \succeq 0.
\end{eqnarray*}
Therefore:
\begin{eqnarray*}
    \left(\Sigma^{(t+1)}\right) = \left( (\Sigma^{(t)})^{-1} + \frac{1}{\tilde{\tau}^2}\mathbf{e}_i\mathbf{e}_i^T \right)^{-1} \preceq \Sigma^{(t)}.
\end{eqnarray*}
\end{proof}
\VarianceReduction*
\begin{proof}
 Since $\pi^{(t)}$ is Gaussian we have $\textrm{Var}_{\phi^{(t)}}(\vtheta^T\vx) = \vx^T\Sigma^{(t)}\vx$.
 By Lemma \ref{lemma:loewner}, $\Sigma^{(t+1)}\preceq \Sigma^{(t)}$, and therefore $\vx^T\Sigma^{(t+1)}\vx \leq \vx^T\Sigma^{(t)}\vx$ for every $\mathbf{x} \in \mathbb{R}^p$. 
\end{proof}

\section{Derivation of $\gamma_t^{\mu, *}$ and $\gamma_t^*$ for Squared Error Risk and Total Survival Likelihood}\label{app:derivation_gamma}

We derive here explicit approximations of the two critical Verifier accuracy thresholds introduced in the paper: $\gamma_t^{\mu,*}$, defined in Assumption~\ref{assuption:mean_calibr_cred}, and $\gamma_t^*$, defined in Theorem~\ref{theo:soundness} and Eq.~\eqref{eq:gamma_star}.
We focus on the Gaussian constraint update case and show that $\gamma_t^* < \tfrac{1}{2}$, while $\gamma_t^{\mu,*} > \tfrac{1}{2}$, under the following explicit set of assumptions. We work under Assumptions \ref{ass:gaussian} and \ref{ass:smoothness_and_convexity}, with Definition \ref{def:incorrect_claim} for define a incorrect claim and we apply the overshoot safeguard (Equation \eqref{form:overshooting}).

\paragraph{Derivation of $\gamma^{\mu, *}$.}
We derive the threshold $\gamma_t^{\mu,*}$ of Assumption~\ref{assuption:mean_calibr_cred}, instantiating the general per-round condition of the proof of Theorem~\ref{theo:mean_soundness} (Appendix~\ref{app:proof_mean_soundness}, Step~2) in closed form under the Gaussian constraint update.\\
From the proof \ref{app:proof_mean_soundness}, we can reintroduce the general conditional benefit and harm magnitudes,
\begin{equation*}
    C_t^\mu := -\mathbb{E}[\Delta\mathcal{R}_{\mu}^{(t)} \mid A_t^\mu,\, V_t=\mathrm{Accept}], \qquad C_t^{-\mu} := \mathbb{E}[\Delta\mathcal{R}_{\mu}^{(t)} \mid (A_t^\mu)^c,\, V_t=\mathrm{Accept}],
\end{equation*}
and the resulting threshold, $\gamma_t \geq C_t^{-\mu}/(C_t^\mu+C_t^{-\mu}) =: \gamma_t^{\mu,*}$ (Equation~\eqref{eq:app_gamma_mu_star_general}), which holds for \emph{any} claim distribution. What remains is to evaluate $C_t^\mu, C_t^{-\mu}$ explicitly for the Gaussian constraint update.\\
\\
Recall the accepted-round change in the Mean Risk from the Taylor expansion of Section~\ref{app:compare_def_correct},
\begin{equation}
\label{eq: delta R mu expansion}
    \Delta\mathcal{R}_{\mu}^{(t)}
    = \nabla_i \mathcal{R}_{\vmu^{(t-1)}}\,\Delta\mu
    + \tfrac{1}{2}H_{ii}(\vmu^{(t-1)})(\Delta\mu)^2 ,
\end{equation}
and write, for a claim of fixed magnitude $|\Delta\mu|$,
\begin{equation*}
    g \coloneqq |\nabla_i \mathcal{R}_{\vmu^{(t-1)}}|\,|\Delta\mu| > 0,
    \qquad
    q \coloneqq \tfrac{1}{2}H_{ii}(\vmu^{(t-1)})(\Delta\mu)^2 \geq 0 .
\end{equation*}
\\
We instantiate $(A_t^\mu)^c$ concretely via the symmetric negation model (Definition~\ref{def:incorrect_claim}): the incorrect claim is the mirror of the correct one, inducing the mean shift $-\Delta\mu$ with unchanged magnitude $|\Delta\mu|$.
\begin{definition}[Incorrect claim as symmetric negation]
\label{def:incorrect_claim}
Let $c_{t}$ be a valid claim on coordinate $i$ with centre $\mu_{c_{t}}$, variance $\tau^2_{c_{t}}$ and credibility weight $\gamma_{t}$.
We define its incorrect counterpart $\bar{c}_{t}$ as the mirror image of $c_{t}$,
\[
  \mu_{\bar{c}_{t}} := 2\mu^{(t-1)}_i - \mu_{c_{t}},
  \qquad
  \tau^2_{\bar{c}_{t}} := \tau^2_{c_{t}},
  \qquad
  \gamma^{\bar{c}}_{t} := \gamma_{t}.
\]
Consequently, by Equations~\eqref{eq:Sigma_update}--\eqref{eq:Mu_update},
\[
  \Delta\bar{\mu}_i = -\Delta\mu_i
  \qquad\text{and}\qquad
  \Delta\bar{\sigma}^2_{ii} = \Delta\sigma^2_{ii},
\]
i.e.\ the incorrect claim induces a mean shift of the same magnitude in the opposite direction, but with the same variance shift.
\end{definition}
In the sense of Assumption~\ref{assuption:mean_calibr_cred}, the correct claim moves the mean along the descent direction:
\begin{equation*}
    \Delta\mathcal{R}_{\mu}^{+} = -g + q , \qquad
    \Delta\mathcal{R}_{\mu}^{-} = +g + q ,
\end{equation*}
for the correct and mirror-incorrect claim respectively. Under this model,
\begin{equation*}
    C_t^{\mu} = -\Delta\mathcal{R}_{\mu}^{+} = g - q, \qquad C_t^{-\mu} = \Delta\mathcal{R}_{\mu}^{-} = g + q,
\end{equation*}
consistent with $C_t^\mu, C_t^{-\mu}\geq0$ requiring $C_t^\mu = g-q>0$. Substituting into the general threshold formula:
\begin{equation}
    \label{eq:def_gamma_t^mu,*}
    \gamma_t^{\mu,*} = \frac{C_t^{-\mu}}{C_t^{\mu} + C_t^{-\mu}}
    = \frac{g + q}{(g - q) + (g + q)}
    = \frac{g + q}{2g}
    = \frac{1}{2} + \frac{q}{2g}
    = \frac{1}{2} + \frac{H_{ii}(\vmu^{(t-1)})\,|\Delta\mu|}{4\,|\nabla_i \mathcal{R}_{\vmu^{(t-1)}}|}.
\end{equation}
The threshold exceeds $\tfrac12$ whenever $q>0$, i.e.\ whenever $H_{ii}>0$ (always true under the working Assumption~\ref{ass:smoothness_and_convexity}); it also requires $C_t^\mu = g-q>0$, the \emph{no-overshoot condition}
\begin{equation*}
    |\Delta\mu| \;<\; \frac{2\,|\nabla_i\mathcal{R}_{\vmu^{(t-1)}}|}{H_{ii}(\vmu^{(t-1)})},
\end{equation*}
without which even a correct claim can decrease the Mean Risk and the threshold degenerates. This is precisely the direction-sensitivity boundary already identified in Section~\ref{app:compare_def_correct}; the condition under which $\Delta\mathcal{R}^{(t)}_{\mu}$ remains sensitive to claim direction. This request is always satisfied by the working assumption of applying the overshoot safeguard (Equation \eqref{form:overshooting}) throughout the elicitation process.

\paragraph{Derivation of $\gamma^*$.}
We derive the threshold $\gamma^*$ of Theorem \ref{theo:soundness}, instantiating the general per-round condition of the proof of Theorem~\ref{theo:soundness} (Appendix~\ref{app:proof soundness}) in closed form under the Gaussian constraint update.\\
\\
By the proof of Theorem~\ref{theo:soundness} (Appendix~\ref{app:proof soundness}),
the covariance between $\phi_{c_t}^{\gamma_t}$ and $R_{\boldsymbol\theta}$ equals the
change in Bayesian Risk induced by an accepted claim. Combining the Mean Risk
expansion~\eqref{form:expansion_mean_risk} with the variance-penalty change \eqref{eq:delta_R} gives
\begin{equation}
  \frac{\mathrm{Cov}_{\pi^{(t-1)}}(\phi_{c_t}^{\gamma_t},\,R_{\boldsymbol\theta})}{Z_t}
  = \Delta\mathcal{R}^{(t)}
  \approx \nabla_i R_{\vmu^{(t-1)}}\,\Delta\mu
  - \tfrac{1}{2}H_{ii}(\vmu^{(t-1)})\big(\Delta\sigma^2 - (\Delta\mu)^2\big).
  \label{eq:cov_expansion_correct}
\end{equation}
We introduce two assumptions:
\begin{assumption}[Gradient dominates curvature]\label{ass:C5}
    \[
      |\nabla_i \mathcal{R}_{\vmu^{(t-1)}}|\cdot|\Delta\mu|
      > \tfrac{1}{2}H_{ii}(\vmu^{(t-1)})\cdot\Delta\sigma^2,
    \]
    where $\Delta\sigma^2 \overset{\triangle}{=} \sigma_{ii}^{2 \ (t-1)} -
    \sigma_{ii}^{2 \ (t)} > 0$.  This constraint ensures that $C_t^- > 0$, i.e.\
    incorrect claims are harmful in expectation.
  \end{assumption}
  
\begin{assumption}[Small mean shift relative to variance reduction]\label{ass:C6}
 \[
      (\Delta\mu)^2 < \Delta\sigma^2.
    \]   
\end{assumption}
We can thus prove the following property:
\begin{proposition}\label{prop:gamma_below_half_correct}
Under the working Assumptions\ref{ass:gaussian} and \ref{ass:smoothness_and_convexity}, and Assumptions \ref{ass:C5}--\ref{ass:C6}, the first-order approximated critical threshold satisfies:
\begin{equation*}
  \gamma_t^*
  \;=\; \frac{1}{2}
  \;-\; \underbrace{
    \frac{H_{ii}(\vmu^{(t-1)})\,\Delta\sigma^2}
         {4\,|\nabla_i R_{\vmu^{(t-1)}}|\cdot|\Delta\mu|}
  }_{=:\,\eta_{t-1}\,>\,0}
  \;<\; \frac{1}{2}.
  \label{eq:gamma_below_half_correct}
\end{equation*}
\end{proposition}

\begin{proof}
By definition of gradient alignment (Definition \ref{def:mean_correctness}), correct claims lead to
\[
  \Delta \mu \cdot\nabla_i R_{\vmu^{(t-1)}} \;<\; 0.
\]
Therefore the gradient term in~\eqref{eq:cov_expansion_correct} is
negative.\\
\\
We now define $g \overset{\triangle}{=} |\nabla_i R_{\vmu^{(t-1)}}\cdot\Delta\mu| =
|\nabla_i R_{\vmu^{(t-1)}}|\cdot|\Delta\mu| > 0$.\\
\\
For the correct claim, $\mathrm{Cov}/Z_t < 0$ by Definition \ref{def:correctness}, therefore:
\begin{equation}
  C_t
  \;=\; -\frac{\mathrm{Cov}_{\pi^{(t-1)}}(\phi_{c_t}^{\gamma_t}, R)}{Z_t}
  \;\approx\; g + \tfrac{1}{2}H_{ii}(\vmu^{(t-1)})\cdot\Delta\sigma^2
  \;>\; 0.
  \label{eq:Ct_correct}
\end{equation}
For the incorrect claim under Definition \ref{def:incorrect_claim} (symmetric negation) we have:
\begin{equation}
  C_t^-
  \;\approx\; g - \tfrac{1}{2}H_{ii}(\vmu^{(t-1)})\cdot\Delta\sigma^2
  \;>\; 0,
  \label{eq:Ctm_correct}
\end{equation}
where $C_t^- > 0$ follows from Assumption \ref{ass:C5} (gradient dominates
curvature).
\\
Adding~\eqref{eq:Ct_correct} and~\eqref{eq:Ctm_correct}, the
curvature terms cancel:
\begin{equation}
  C_t + C_t^-
  \;\approx\; 2g
  \;=\; 2\,|\nabla_i R_{\vmu^{(t-1)}}|\cdot|\Delta\mu|
  \;>\; 0.
  \label{eq:sum_correct}
\end{equation}
Substituting~\eqref{eq:Ctm_correct} and~\eqref{eq:sum_correct} into the definition of $\gamma^*_t$ given in Appendix \ref{app:proof soundness}, Equation \eqref{eq:gamma_star}:
\begin{align*}
  \gamma_t^*
  &\;\approx\;
  \frac{g - \frac{1}{2}H_{ii}(\vmu^{(t-1)})\,\Delta\sigma^2}{2g}
  \nonumber\\[6pt]
  &\;=\; \frac{1}{2}
  \;-\; \frac{H_{ii}(\vmu^{(t-1)})\,\Delta\sigma^2}
             {4g}
  \nonumber\\[6pt]
  &\;=\; \frac{1}{2}
  \;-\; \frac{H_{ii}(\vmu^{(t-1)})\,\Delta\sigma^2}
             {4\,|\nabla_i \mathcal{R}_{\vmu^{(t-1)}})|\cdot|\Delta\mu|} := \frac{1}{2} - \eta_{t-1},
  \label{eq:gamma_algebra_correct}
\end{align*}
\\
where $\eta_{t-1} > 0$.
\end{proof}

\paragraph{$\gamma_t^*$ and $\gamma_t^{\mu,*}$ approximation for Squared Error and Bayesian Risk}
Both critical thresholds are derived by approximating the risk change induced by an accepted claim via a local second-order expansion around the current mean $\vmu^{(t)}$: $\gamma_t^*$ is computed expanding the full Cox survival loss $\mathcal{R}(\theta)$ (Equation \eqref{eq:cov_expansion_correct}) and is dominated by the variance-penalty term, while $\gamma_t^{\mu,*}$ is computed expanding only the mean-quality term $\mathcal{R}_{\mu^{(t)}}$ along the coordinate updated by the claim (Equation \eqref{eq: delta R mu expansion}), using the gradient $\nabla_i\mathcal{R}_{\vmu^{(t)}}$ and curvature $H_{ii}(\vmu^{(t)})$. For squared error regression, both expansions are exact, since the risk is quadratic and the Taylor series truncates after the Hessian term with no remainder. For the Cox survival loss (partial and full likelihood), the risk is smooth, convex, and twice continuously differentiable, with bounded second derivatives on compact subsets of the parameter space $\Theta$ and feature space $\mathbf{X}$ under $\|\mathbf{X}\|\le B$ and $\|\vtheta\|\le M$, so both expansions remain locally accurate and the overshoot term $\tfrac12 H_{ii}(\Delta\mu)^2$ is well controlled for bounded update steps $|\Delta\mu|$. In this regime, both thresholds are principled, computable approximations to the true critical Verifier accuracy: $\gamma_t^*$ can fall below $\tfrac12$, while $\gamma_t^{\mu,*}$ always exceeds it.

\section{Gaussian prior update formula}\label{app:gaussian_update}
The prior for the parameters $\vtheta$ at round $t$ is a multivariate:
\begin{equation*}
  \pi^{(t)}(\vtheta)
  = \mathcal{N}(\vtheta;\, \vmu^{(t)},\, \Sigma^{(t)})
  \;\propto\; \exp\!\left(
    -\tfrac{1}{2}(\vtheta - \vmu^{(t)})^T (\Sigma^{(t)})^{-1} (\vtheta - \vmu^{(t)})
  \right).
  \label{eq:prior}
\end{equation*}
We write $\sigma_{ij}^{(t)} = [\Sigma^{(t)}]_{ij}$ for the $(i,j)$ entry of
the covariance matrix, and $\vsigma_i^{(t)} = \Sigma^{(t)}\mathbf{e}_i$ for
its $i$-th column, using the $i$-th standard basis vector $\mathbf{e}_i \in \mathbb{R}^p$. When an expert claim $c_{t+1}$ affecting coordinate $i$ of $\vtheta$ is accepted at round $t+1$, the corresponding Gaussian constraint with confidence weight $\gamma_{t+1} \in (0,1]$, with centre $\mu_{c_{t+1}} \in \mathbb{R}$, and scale $\tilde\tau_{t+1} > 0$ is:
\begin{equation*}
  \phi_{c_{t+1}}^{\gamma_{t+1}}(\vtheta)
  = \exp\!\left(-\frac{(\theta_i - \mu_{c_{t+1}})^2}{2\tilde\tau_{t+1}^2}\right),
  \qquad \tilde\tau_{t+1}^2 = \frac{\tau_{c_{t+1}}^2}{\gamma_{t+1}}.
  \label{eq:gaussian_constraint}
\end{equation*}
Using the $i$-th standard basis vector $\mathbf{e}_i \in \mathbb{R}^p$, we can write $\theta_i = \mathbf{e}_i^T\vtheta$
and express the constraint as a function of the full vector:
\begin{equation*}
  \phi_{c_{t+1}}^{\gamma_{t+1}}(\vtheta)
  = \exp\!\left(-\frac{(\mathbf{e}_i^T\vtheta - \mu_{c_{t+1}})^2}{2\tilde\tau_{t+1}^2}\right).
  \label{eq:constraint_vec}
\end{equation*}
The SVIPE update on \textsc{Accept} is:
\begin{equation*}
  \pi^{(t+1)}(\vtheta)
  \propto \pi^{(t)}(\vtheta)\phi_{c_{t+1}}^{\gamma_{t+1}}(\vtheta).
  \label{eq:update}
\end{equation*}
Both $\pi^{(t)}$ and $\phi_{c_{t+1}}^{\gamma_{t+1}}$ are exponentials of quadratics in $\vtheta$.  Their product is obtained by completing the square and is proportional to a Gaussian with updated precision and mean \cite{bishop2006pattern,murphy2012machine}:
\begin{eqnarray}
    \label{eq:Sigma_update}
    \left(\Sigma^{(t+1)}\right)^{-1} &=& \left(\Sigma^{(t)}\right)^{-1} + \frac{1}{\tilde{\tau}_{t+1}^2}\mathbf{e}_i\mathbf{e}_i^T,\\
    \label{eq:Mu_update}
    \vmu^{(t+1)} &=& \Sigma^{(t+1)} \left( \left(\Sigma^{(t)}\right)^{-1}  \vmu^{(t)} +  \frac{\mu_{c_{t+1}}}{\tilde{\tau}_{t+1}^2}\mathbf{e}_i\right).
\end{eqnarray}
Equations \eqref{eq:Sigma_update} and \eqref{eq:Mu_update} can rewritten to match the univariate case. This formulation will be use into Sections \ref{app:compare_def_correct} and \ref{sec:variance reduction}.
\begin{eqnarray}
  \frac{1}{\sigma_{ii}^{2 \ (t+1)}} =\frac{1}{\sigma_{ii}^{2 \ (t)}}+\frac{1}{\tilde\tau_{t+1}^2}
  &\Rightarrow& \sigma_{ii}^{2 \ (t+1)} =\frac{\sigma_{ii}^{2 \ (t)}\,\tilde\tau_{t+1}^2}{\sigma_{ii}^{2 \ (t)}+\tilde\tau_{t+1}^2},
  \label{eq:var_update_univ}\\
  \mu_i^{(t+1)} =\frac{\tilde\tau_{t+1}^2\,\mu_i^{(t)}+\sigma_{ii}^{2 \ (t)}\,\mu_{c_{t+1}}}{\sigma_{ii}^{2 \ (t)}+\tilde\tau_{t+1}^2} &\Rightarrow&
  \Delta\mu_i:=\mu_i^{(t+1)}-\mu_i^{(t)} =\frac{\sigma_{ii}^{2 \ (t)} \ \big(\mu_{c_{t+1}}-\mu_i^{(t)}\big)}{\sigma_{ii}^{2 \ (t)}+\tilde\tau_{t+1}^2}.
  \label{eq:delta_mu_univ}
\end{eqnarray}

\section{Survival analysis implementation}
\label{app:implementation_survival}
We model survival using the Cox proportional hazards framework, where the hazard function is defined as
\begin{equation*}
h(t|x) = h_0(t) \cdot \exp(\vtheta x).
\end{equation*}
Here, $h_0(t)$ denotes the baseline hazard, capturing the underlying risk of the event at time $t$ in the absence of covariate effects. The term $\exp(\vtheta x)$ represents a multiplicative effect of the covariates, scaling the baseline hazard according to the covariate value.
\\
The aim of the SVIPE framework is to elicit information about the distributions of $h_0(t)$ and $\vtheta$. Depending on the knowledge extracted, we can adapt the computation of the survival function accordingly.

\subsection{MLC dataset}
We construct patient-specific survival functions by anchoring on evidence from randomized controlled trials (RCTs). First, we identify an \emph{anchor trial} whose population closely matches the target patient profile and extract the corresponding subgroup Kaplan--Meier estimate $S_{\text{ref}}(t)$, which serves as a baseline survival curve. 
\\
We then adjust this reference curve to account for differences in patient covariates. Under the proportional hazards assumption, the hazard function satisfies $h(t \mid x) = h_0(t)\exp(\vtheta x)$, implying that deviations from the reference profile $x_{\text{ref}}$ induce a multiplicative shift in hazard:
\begin{equation*}
    h(t \mid x) = h_{\text{ref}}(t) \cdot \exp(\vtheta \Delta_x), \quad \text{where } \Delta_x = x - x_{\text{ref}}.
\end{equation*}
This translates into a transformation of the survival function:
\begin{equation*}
    S(t \mid x) = S_{\text{ref}}(t)^{\exp(\vtheta \Delta_x)}.
\end{equation*}
In practice, covariate-specific hazard ratios HR (and consequently $\vtheta$) and $S_{ref}$ distribution are obtained from the elicitation framework (SVIPE), and combined to produce a personalized survival curve. This approach allows us to leverage published clinical evidence while adapting it to individual patient characteristics.

\paragraph{Prior over the reference survival.}
We construct a prior over the reference survival function $S_{\text{ref}}(t)$ starting from a Kaplan--Meier (KM) estimate. At each event time $t_j$, conditional on $n_j$ individuals at risk, the number of events $d_j$ is modeled as $d_j \sim \text{Binomial}(n_j, h_j)$, where $h_j$ denotes the discrete hazard. The maximum likelihood estimator $\hat{h}_j = d_j / n_j$ is unbiased with variance $h_j(1-h_j)/n_j$.
\\
The KM estimator can be written as $\log \hat{S}(t) = \sum_{j: t_j \leq t} \log(1 - \hat{h}_j)$. Applying a delta-method approximation (\citep{vandervaart1998asymptotic}) and exploiting independence across event times, we obtain:
\begin{equation*}
    \log \hat{S}(t) \approx \mathcal{N}\left( \log S(t), \sum_{j: t_j \leq t} \frac{d_j}{n_j(n_j - d_j)} \right),
\end{equation*}
which corresponds to Greenwood's variance formula (\citep{klein2003survival}).
\\
In practice, we reconstruct $d_j$ from the KM curve and $n_j$ (usually present in the papers) and define a Gaussian prior over $\log S_{\text{ref}}(t)$. Samples from this prior are obtained by drawing from this Gaussian distribution.

\paragraph{Prior over the HRs.}
The elicitation procedure provides estimates of HRs, which are then used to derive the coefficients $\vtheta$ of the proportional hazards model. Since $HR = \exp(\vtheta \Delta_x)$, taking the logarithm yields a linear relationship:
\begin{equation*}
    \vtheta = \frac{\log(HR)}{\Delta_x}.
\end{equation*}
To construct a principled prior over HRs while enforcing their positivity, we place a Gaussian prior on the log-hazard ratio. From the literature, we typically extract a point estimate of the HR together with its $95\%$ confidence interval (CI). This naturally induces a Gaussian prior of the form:
\begin{equation*}
    \log(HR) \sim \mathcal{N}(\mu, \sigma^2),
\end{equation*}
where
\begin{equation*}
    \mu = log(HR_{mean}), \quad \sigma = \frac{log(CI_{upper}) - log(CI_{lower})}{2 \cdot 1.96}.
\end{equation*}
Thanks to these distributions, we are able to sample $\theta$ values.
\\
Two cases arise in practice.\\
\textbf{(i) Single-point HR:} when only one hazard ratio comparing two groups is available, we directly obtain:
\begin{equation*}
    \vtheta =  \frac{\log(HR)}{\Delta_x}.
\end{equation*}
\\
\textbf{(ii) Multiple HR points:} when hazard ratios are available at different covariate levels, we estimate $\vtheta$ via a log-linear fit:
\begin{equation*}
    \vtheta = \frac{\log(HR_2) - \log(HR_1)}{x_2 - x_1},
\end{equation*}
which corresponds to a finite-difference approximation of the slope. In this case, uncertainty is propagated from both HR estimates, yielding a Gaussian prior on $\vtheta$.
\\
This construction enables a principled mapping from heterogeneous clinical evidence to coherent priors over model parameters, while explicitly accounting for uncertainty in the elicited quantities.

\subsection{FHS dataset}
In this case, the elicitor was not able to identify an appropriate anchoring randomized controlled trial (RCT). As a result, we revert to the standard formulation of the Cox proportional hazards model to construct the survival function. In particular, the survival function is expressed as:
\begin{equation*}
    S(t \mid x) = S_0(t)^{\exp(\vtheta x)},
\end{equation*}
where $S_0(t)$ denotes the baseline survival function.

\paragraph{Prior on the baseline survival.}
We construct a prior over the baseline survival function by leveraging parametric evidence from the literature. In particular, the study (PMID: 23793713, \citep{hayes2013ukpds}) models the baseline hazard using a Gompertz distribution. The hazard, cumulative hazard, and survival functions are given by:
\begin{gather*}
    h_0(t) = \exp(\phi t + \lambda), \\
    h(t \mid x) = \exp(\phi t + \lambda + \vtheta x), \\
    H(t \mid x) = \frac{\exp(\phi t) - 1}{\phi} \cdot \exp(\lambda + \vtheta x), \\
    S(t \mid x) = \exp\left(-H(t \mid x)\right).
\end{gather*}
We place independent Gaussian priors on the Gompertz parameters $\phi$ and $\lambda$. Their values are reported in the study in terms of point estimates and standard errors, which can be directly mapped to normal distributions. This yields a principled and uncertainty-aware prior over the baseline survival function.

\subsection{Bayesian and Mean Risk}
For both the \MLC{} and \FHS{} datasets, the loss is the event-normalized negative
partial loglikelihood of the Cox proportional hazards model. Let
$\{(\vx_k, T_k, \delta_k)\}_{k=1}^{N}$ denote the covariate vectors $\vx_k \in \mathbb{R}^p$,
observed times $T_k$ and event indicators $\delta_k \in \{0,1\}$, let
$D = \sum_{k=1}^{N} \delta_k$ be the number of observed events, and let
$\mathcal{A}(T_k) = \{ j : T_j \geq T_k \}$ be the risk set at $T_k$. For a fixed
parameter $\vtheta$, the expected loss $\mathcal{R}_{\vtheta}$ is
\begin{equation}
    \label{eq:negative_partial_loglikelihood}
    \mathcal{R}(\vtheta) \;=\; -\frac{1}{D}\,\ell(\vtheta)
    \;=\; -\frac{1}{D}\sum_{k:\,\delta_k=1}\Big(\vx_k^\top\vtheta
    \;-\; \log \sum_{j\in\mathcal{A}(T_k)} \exp(\vx_j^\top\vtheta) \Big),
\end{equation}
\\
Following Section~\ref{sec:theory}, we report two quantities derived from
\eqref{eq:negative_partial_loglikelihood}. The \emph{Mean Risk}
$\mathcal{R}_{\vmu^{(t)}} = \mathcal{R}(\vmu^{(t)})$ is the loss evaluated at the
prior mean. The \emph{Bayesian Risk}
$\mathcal{R}(\pi^{(t)}) = \mathbb{E}_{\vtheta\sim\pi^{(t)}}[\mathcal{R}(\vtheta)]$ is the
loss averaged over the prior, estimated by Monte Carlo as
\begin{equation}
    \label{eq:bayesian_risk_mc}
    \widehat{\mathcal{R}}(\pi^{(t)}) \;=\; \frac{1}{S}\sum_{s=1}^{S}
    \mathcal{R}\big(\vtheta^{(s)}\big),
    \qquad \vtheta^{(s)} \overset{\text{i.i.d.}}{\sim}
    \mathcal{N}\big(\vmu^{(t)}, \Sigma^{(t)}\big).
\end{equation}
Writing $w_j(\theta) = \exp(\vx_j^\top\theta)$ and
$\bar{\vx}(T_k;\theta) = \sum_{j\in\mathcal{A}(T_k)} \vx_j\, w_j(\theta) \big/
\sum_{j\in\mathcal{A}(T_k)} w_j(\theta)$ for the risk-set weighted mean, the close forms of gradient and Hessian of \eqref{eq:negative_partial_loglikelihood} are
\begin{align}
    \label{eq:nabla_R}
    \nabla \mathcal{R}(\theta)
        &= -\frac{1}{D}\sum_{k:\,\delta_k=1}
           \big(\vx_k - \bar{\vx}(T_k;\theta) \big), \\
    \label{eq:hessian_R}
    H(\theta)
        &= \frac{1}{D}\sum_{k:\,\delta_k=1}
           \frac{\sum_{j\in\mathcal{A}(T_k)} w_j(\theta)\,
           \big(\vx_j - \bar{\vx}(T_k;\theta)\big)\big(\vx_j - \bar{\vx}(T_k;\theta)\big)^\top}
           {\sum_{j\in\mathcal{A}(T_k)} w_j(\theta)}.
\end{align}
Evaluated at $\vtheta = \vmu^{(t)}$, the $i$-th entry of \eqref{eq:nabla_R} and the
diagonal entry $H_{ii}(\vmu^{(t)})$ give the quantities entering the Mean Risk
expansion \eqref{eq: delta R mu expansion} and the threshold $\gamma_t^{\mu,*}$ (presented in Proposition \ref{prop:gamma_below_half_correct}).

\section{Weight Updating Rules}
\label{app:weight_updating_rule}
To fully specify the prior distributions over the model parameters, it remains to define the weights $\gamma_t$ associated with the accepted claims.\\
This quantity is iteratively updated within the inner loop according to
\[
  \gamma_t^{(k+1)} \;=\; \Pi_{[0,1]}\!\left(\gamma_t^{(k)} + \xi_{t,k}\right),
\]
as introduced in Section~\ref{sec:inner}, where $\Pi_{[0,1]}$ denotes projection onto the interval $[0,1]$.

\paragraph{Uninformative baseline.}
Every claim begins from the same uninformative baseline,
\[
  \gamma_t^{(0)} \;=\; \gamma_{\mathrm{base}},
\]
where $\gamma_{\mathrm{base}} < \gamma_{\min}$, so no claim is accepted
without further evidence. The inner loop must accumulate sufficient positive
increments to lift $\gamma_t^{(k)}$ above $\gamma_{\min}$ before an
\textsc{Accept} verdict can be issued.

\paragraph{Increment $\xi_{t,k}$.}
The increment is based on the type of evidence supporting the claim. We assign a credibility score $\alpha$ that reflects the epistemic reliability of the source, as specified in Table~\ref{tab:source_types}. This score is further adjusted by a correction factor $C_{\mathrm{correction}}$, which accounts for the degree of approximation involved in the claim. Finally, $\xi_{t,k}$ is set to be inversely proportional to the number of iterations $K$, preventing the cumulative contribution from rapidly saturating to 1 without sufficient certainty.\\
The increment thus becomes:
\begin{equation*}
    \xi_{t,k} = \frac{\alpha + C_{\mathrm{correction}}}{k+2}.
\end{equation*}
\begin{table}[h]
\centering
\caption{Source types and corresponding $\alpha$ value.}
\label{tab:source_types}
\begin{tabular}{l c}
\toprule
\textbf{Source type} & $\alpha$ \\
\midrule
Systematic meta-analysis           & 1.00 \\
Randomized controlled trial        & 0.85 \\
Prospective cohort study           & 0.65 \\
Cross-sectional / retrospective    & 0.45 \\
Mechanistic / theoretical argument & 0.35 \\
Expert opinion (no primary source) & 0.20 \\
Anecdotal / case report            & 0.05 \\
\bottomrule
\end{tabular}
\end{table}
\\
The denominator $k+2$ is a design choice with two motivations.\\
First, since the inner loop starts at $k=0$, the first increment is at most $(\alpha - C_{\mathrm{correction}})/2 \leq 1/2$, so no single source, not even a systematic meta-analysis, can saturate the confidence score on its own.\\
Lastly, the steps $1/(k+2)$ are not summable, $\sum_{k=0}^{K} 1/(k+2) \to \infty$, so the step sizes alone never prevent acceptance: any sufficiently long sequence of supporting sources lifts $\gamma_t^{(k)}$ above $\gamma_{\min}$, while each additional source contributes less than the previous one. Since later sources contribute less and less, so a long sequence of weak sources cannot easily push $\gamma_t$ to saturation.\\
\\
We can identify the following rules for the $C_{\mathrm{correction}}$ value:
\begin{itemize}
    \item \textbf{Unverifiable claim.} If the claim cannot be located in the
    source, the $C_{\mathrm{correction}}$ value is collapsed to $\alpha$. The idea is that non verifiable claim should not enter into the prior. 

    \item \textbf{Derived claim.} If the claim must be derived rather than read
    directly (e.g.\ by aggregating hazard ratios): $C_{\mathrm{correction}} = -0.05$.

    \item \textbf{Approximate or mismatched claim.} If the derivation requires
    additional approximations (e.g.\ mapping a dichotomic variable into continuous one, by assigning a representative value to each group), or the claim does not exactly match the target quantity (e.g.\ progression-free rather than overall survival): $C_{\mathrm{correction}} = -0.10$.

    \item \textbf{Explicitly supported claim.} If the claim is directly and
    explicitly stated in the source: $C_{\mathrm{correction}} = +0.10$.
\end{itemize}
The inner loop terminates at $k_{\mathrm{stop}}$ or when $\gamma_t^{(k)} > \gamma_{min}$ as defined in
Section~\ref{sec:inner}. The final score $\gamma_t^{(final)}$
determines the verdict and, upon acceptance, weights the prior update
(cf.\ Equation~\eqref{eq:updating_formula}).

\section{Example of Inner Loop}
\label{app:example_update_weights}
In this section, we illustrate the behavior of the inner loop on the MLC dataset for the covariate \emph{ECOG}. We set the thresholds $\gamma_{\min} = 0.5$, $\gamma_{\text{base}} = 0.1$, and the maximum number of iterations to $k_{\max} = 10$.

\paragraph{Initial claim.}
The Verifier agent receives a claim from \emph{PMID: 27718847} \citep{reck2016} summarized into the Table \ref{tab:ECOG}.
\begin{table}[h]
\centering
\caption{Hazard ratios for progression free survival for different ECOG staus scores.}
\begin{tabular}{l c}
\toprule
\textbf{ECOG} & HR (95\% CI) \\
\midrule
0 & 0.45 (0.26--0.77) \\
1 & 0.51 (0.35--0.73) \\
\bottomrule
\label{tab:ECOG}
\end{tabular}
\end{table}

\paragraph{Initialization of the first weight.}
The Verifier agent initiates the verification process by computing the initial increment $\xi_{t,0}$.
\\
The supporting evidence is drawn from a randomized controlled trial, yielding $\alpha = 0.85$. However, the extracted knowledge pertains to progression-free survival rather than overall survival, which introduces a mismatch with the target quantity. Accordingly, a correction term $C_{\text{correction}} = -0.1$ is applied.
\\
The resulting initial weight is:
\begin{equation*}
    \gamma_t^{(0)} = \gamma_{\text{base}} + \xi_{t,0} = 0.1 + \frac{0.85 - 0.1}{2} = 0.475.
\end{equation*}
Since 
$\gamma_t^{(0)} < \gamma_{\min}$ and $k=0 < k_{max}$, the claim is neither rejected nor accepted. Therefore, the inner loop is activated for further refinement.

\paragraph{Inner loop.}
A new claim is proposed by the Expert agent based on \emph{PMID: 36725084} \citep{ready2023checkmate817}, summarized in Table~\ref{tab:ECOG2}.
\begin{table}[h]
\centering
\caption{Overall survival (OS) by ECOG performance status.}
\label{tab:ECOG2}
\begin{tabular}{l c}
\toprule
\textbf{ECOG} & Median OS (months, 95\% CI) \\
\midrule
0--1    & 16.8 (14.6--22.4) \\
2    & 9.0 (5.5--12.9) \\
\bottomrule
\end{tabular}
\end{table}
\\
Since hazard ratios (HRs) are not directly reported, they are approximated from the median survival times assuming an exponential survival model:
\begin{equation}
\label{eq:HR_from_median}
    S(t_{\text{median}}) = 0.5 = exp(-HR \cdot t_{\text{median}})
    \quad \Rightarrow \quad
    HR = -\frac{\ln(0.5)}{t_{\text{median}}}.
\end{equation}
The following step consists in updating the confidence weight associated with the claim. In this case, we have $\alpha = 0.85$ and $C_{\text{correction}} = -0.1$.
\begin{equation*}
    \gamma_t^{(1)} = \gamma_t^{(0)} + \xi_{t,1} 
    = 0.475 + \frac{0.85 - 0.1}{3} = 0.725.
\end{equation*}
Since $\gamma_t^{(1)} \geq \gamma_{\min}$, the acceptance threshold is reached and the inner loop terminates.\\
\\
The last step consists in updating the claim.\\
Since hazard ratios (HRs) are not directly reported, they are approximated following the Equation \eqref{eq:HR_from_median}. The HRs from the two sources refer to different covariate contrasts, so before merging them we rescale both to a common contrast, the per-unit log-hazard $\theta = \log(\mathrm{HR})/\Delta x$.\\
The hazard ratio of ECOG~2 relative to ECOG~0--1 is then the inverse ratio of the
medians,
\begin{equation*}
    \mathrm{HR} = \frac{HR_{ECOG2}}{HR_{ECOG0\text{--}1}}
    = \frac{t_{\text{median},\,0\text{--}1}}{t_{\text{median},\,2}}
    = \frac{16.8}{9.0} = 1.87,
    \qquad \log \mathrm{HR} = 0.624 .
\end{equation*}
Each log-rate inherits the standard error of the log-median:
\begin{equation*}
    \sigma_{ECOG0\text{--}1} = \frac{\log(22.4/14.6)}{2 \cdot 1.96} = 0.109,
    \qquad
    \sigma_{ECOG2} = \frac{\log(12.9/5.5)}{2 \cdot 1.96} = 0.217.
\end{equation*}
Treating the two cohorts as independent,
$\mathrm{SE}(\log \mathrm{HR}) = \sqrt{\sigma_{ECOG0\text{--}1}^2 + \sigma_{ECOG2}^2} = 0.243$,
which gives
\begin{equation*}
    \mathrm{HR} = 1.87, \qquad
    95\%\ \mathrm{CI} = \exp\big(0.624 \pm 1.96 \cdot 0.243\big) = (1.16,\ 3.01).
\end{equation*}
Representing the ECOG~0--1 group by $x = 0.5$, the contrast corresponds to
$\Delta x = 1.5$, so the per-unit log-hazard is
$\theta = 0.624/1.5 = 0.416$ with standard error $0.243/1.5 = 0.162$.\\
\\
The claim update combines the two claims on the per-unit log-hazard scale through the univariate Gaussian update (Equations~\eqref{eq:var_update_univ} and~\eqref{eq:delta_mu_univ}). The initial claim gives
$\theta_1 = \log(0.51/0.45) = 0.125$ with variance $0.277^2 + 0.188^2 = 0.112$; the
refined claim gives $\theta_2 = 0.416$ with variance $0.162^2 = 0.026$. Hence
\begin{equation*}
    \tau_{c_t^{(1)}}^2 = \frac{0.112 \cdot 0.026}{0.112 + 0.026} = 0.0213,
    \qquad
    \mu_{c_t^{(1)}} = 0.125 + \frac{0.112}{0.112 + 0.026}\,(0.416 - 0.125) = 0.361,
\end{equation*}
so the merged claim has mean $0.361$ and standard error $0.146$, i.e.\ an HR of
$1.43$ $(1.08,\ 1.91)$ per ECOG unit.\\
\\
Upon acceptance, the merged claim enters the prior with weight
$\gamma_t^{(1)} = 0.725$, i.e.\ $\tilde\tau_t^2 = 0.0213/0.725 = 0.0294$. Starting from
the uninformative prior $\mathcal{N}(0, 1)$,
\begin{equation*}
    \sigma_{ii}^{(t+1)} = \frac{1 \cdot 0.0294}{1 + 0.0294} = 0.0285,
    \qquad
    \Delta\mu_i = \frac{1}{1 + 0.0294}\,(0.361 - 0) = 0.350,
\end{equation*}
giving the elicited prior $\theta_{\text{ECOG}} \sim \mathcal{N}(0.350,\ 0.169^2)$,
i.e.\ an HR of $1.42$ $(1.02,\ 1.98)$ per ECOG unit.

\vskip 0.2in
\newpage
\bibliography{arxiv}

@article{mikkola2024,
  author  = {Mikkola, Petrus and others},
  title   = {Prior knowledge elicitation: The past, present, and future},
  journal = {Bayesian Analysis},
  volume  = {19},
  number  = {4},
  pages   = {1129--1161},
  year    = {2024}
}

@book{ohagan2006,
  author    = {O'Hagan, Anthony and others},
  title     = {Uncertain Judgements: Eliciting Experts' Probabilities},
  publisher = {Wiley},
  year      = {2006}
}

@article{soares2024recommendations,
  title={Recommendations on the use of structured expert elicitation protocols for healthcare decision making: a good practices report of an ISPOR task force},
  author={Soares, Marta and Colson, Abigail and Bojke, Laura and Ghabri, Salah and Garay, Osvaldo Ulises and Felli, Jenna K and Lee, Karen and Molsen-David, Elizabeth and Morales-Napoles, Oswaldo and Shaffer, Victoria A and others},
  journal={Value in Health},
  volume={27},
  number={11},
  pages={1469--1478},
  year={2024},
  publisher={Elsevier}
}

@incollection{gosling2017shelf,
  title={SHELF: the Sheffield elicitation framework},
  author={Gosling, John Paul},
  booktitle={Elicitation: The science and art of structuring judgement},
  pages={61--93},
  year={2017},
  publisher={Springer}
}

@book{spiegelhalter2004,
  author    = {Spiegelhalter, David J. and Abrams, Keith R. and Myles, Jonathan P.},
  title     = {Bayesian Approaches to Clinical Trials and Health-Care Evaluation},
  publisher = {Wiley},
  year      = {2004}
}

@article{kadane1998,
  author  = {Kadane, Joseph B. and Wolfson, Lara J.},
  title   = {Experiences in elicitation},
  journal = {The Statistician},
  volume  = {47},
  number  = {1},
  pages   = {3--19},
  year    = {1998}
}

@book{cooke1991,
  author    = {Cooke, Roger M.},
  title     = {Experts in Uncertainty: Opinion and Subjective Probability
               in Science},
  publisher = {Oxford University Press},
  year      = {1991}
}

@article{capstick2024,
  author  = {Capstick, Alexander and Krishnan, Raghu G. and Barnaghi, Payam},
  title   = {{AutoElicit}: Using large language models for expert prior
             elicitation in predictive modelling},
  journal = {arXiv preprint arXiv:2411.17284},
  year    = {2024}
}

@article{ji2023,
  author  = {Ji, Ziwei and others},
  title   = {Survey of hallucination in natural language generation},
  journal = {ACM Computing Surveys},
  volume  = {55},
  number  = {12},
  pages   = {1--38},
  year    = {2023}
}

@inproceedings{lewis2020rag,
  author    = {Lewis, Patrick and others},
  title     = {Retrieval-augmented generation for knowledge-intensive
               {NLP} tasks},
  booktitle = {Advances in Neural Information Processing Systems},
  volume    = {33},
  pages     = {9459--9474},
  year      = {2020}
}

@inproceedings{wang2023selfconsistency,
  author    = {Wang, Xuezhi and others},
  title     = {Self-consistency improves chain of thought reasoning in
               language models},
  booktitle = {International Conference on Learning Representations},
  year      = {2023}
}

@article{bai2022constitutional,
  author  = {Bai, Yuntao and others},
  title   = {Constitutional {AI}: Harmlessness from {AI} feedback},
  journal = {arXiv preprint arXiv:2212.08073},
  year    = {2022}
}

@inproceedings{grunwald2012safe,
  author    = {Gr\"{u}nwald, Peter D.},
  title     = {The safe {B}ayesian: Learning the learning rate via the
               mixability gap},
  booktitle = {Algorithmic Learning Theory (ALT)},
  pages     = {169--183},
  year      = {2012},
  publisher = {Springer}
}

@article{miller2019robust,
  author  = {Miller, Jeffrey W. and Dunson, David B.},
  title   = {Robust {B}ayesian inference via coarsening},
  journal = {Journal of the American Statistical Association},
  volume  = {114},
  number  = {527},
  pages   = {1113--1125},
  year    = {2019}
}

@article{chaloner1995,
  author  = {Chaloner, Kathryn and Verdinelli, Isabella},
  title   = {Bayesian experimental design: A review},
  journal = {Statistical Science},
  volume  = {10},
  number  = {3},
  pages   = {273--304},
  year    = {1995}
}

@article{houlsby2011bald,
  author  = {Houlsby, Neil and Husz\'{a}r, Ferenc and Ghahramani,
             Zoubin and Lengyel, M\'{a}t\'{e}},
  title   = {Bayesian active learning for classification and
             preference learning},
  journal = {arXiv preprint arXiv:1112.5745},
  year    = {2011}
}

@article{hinton2002,
  author  = {Hinton, Geoffrey E.},
  title   = {Training products of experts by minimizing contrastive
             divergence},
  journal = {Neural Computation},
  volume  = {14},
  number  = {8},
  pages   = {1771--1800},
  year    = {2002}
}

@article{parisi2019continual,
  author  = {Parisi, German I. and Kemker, Ronald and Part, Jose L.
             and Kanan, Christopher and Wermter, Stefan},
  title   = {Continual lifelong learning with neural networks:
             A review},
  journal = {Neural Networks},
  volume  = {113},
  pages   = {54--71},
  year    = {2019}
}

@misc{claude_sonnet_2026,
author       = {{Anthropic}},
title        = {{Claude Sonnet (v.4.6)}},
year         = {2026},
month        = {May 5},
note         = {[Large language model]},
url          = {https://claude.ai},
}

@misc{gpt_5_5_2026,
  author       = {{OpenAI}},
  title        = {{GPT-5.5}},
  year         = {2026},
  month        = {April 23},
  note         = {[Large language model]},
  url          = {https://openai.com/index/introducing-gpt-5-5/},
}

@article{tsao2015cohort,
  title={Cohort Profile: The Framingham Heart Study (FHS): overview of milestones in cardiovascular epidemiology},
  author={Tsao, Connie W and Vasan, Ramachandran S},
  journal={International journal of epidemiology},
  volume={44},
  number={6},
  pages={1800--1813},
  year={2015},
  publisher={Oxford University Press}
}

@book{bishop2006pattern,
  title={Pattern recognition and machine learning},
  author={Bishop, Christopher M},
  year={2006},
  publisher={Springer}
}

@book{murphy2012machine,
  title={Machine learning: a probabilistic perspective},
  author={Murphy, Kevin P},
  year={2012},
  publisher={MIT Press}
}

@article{reck2016,
  author  = {Reck, Martin and others},
  title   = {Pembrolizumab versus chemotherapy for {PD-L1}-positive 
             non-small-cell lung cancer},
  journal = {New England Journal of Medicine},
  volume  = {375},
  pages   = {1823--1833},
  year    = {2016}
}

@article{pymc2023,
  title   = {{PyMC}: A Modern and Comprehensive Probabilistic Programming 
             Framework in {P}ython},
  author  = {Oriol Abril-Pla and others},
  journal = {{PeerJ} Computer Science},
  volume  = {9},
  number  = {e1516},
  doi     = {10.7717/peerj-cs.1516},
  year    = {2023}
}

@software{pymc_v5251,
  author    = {{PyMC Developers}},
  title     = {{PyMC} v5.25.1},
  year      = {2025},
  publisher = {Zenodo},
  doi       = {10.5281/zenodo.4603970},
  url       = {https://doi.org/10.5281/zenodo.4603970},
  note      = {Version 5.25.1}
}

@article{lindley1956measure,
  author  = {Lindley, D. V.},
  title   = {On a Measure of the Information Provided by an Experiment},
  journal = {The Annals of Mathematical Statistics},
  volume  = {27}, 
  number = {4}, 
  pages = {986--1005}, 
  year = {1956}
}

@article{kotzing2019first,
  author  = {K{\"o}tzing, Timo and Krejca, Martin S.},
  title   = {First-hitting times under drift},
  journal = {Theoretical Computer Science},
  volume  = {796}, pages = {51--69}, year = {2019}
}

@book{vandervaart1998asymptotic,
  author    = {van der Vaart, A. W.},
  title     = {Asymptotic Statistics},
  publisher = {Cambridge University Press},
  year      = {1998},
  doi       = {10.1017/CBO9780511802256}
}

@book{klein2003survival,
  author    = {Klein, John P. and Moeschberger, Melvin L.},
  title     = {Survival Analysis: Techniques for Censored and Truncated Data},
  edition   = {2},
  publisher = {Springer},
  year      = {2003},
  doi       = {10.1007/b97377}
}

@article{hayes2013ukpds,
  author  = {Hayes, A. J. and Leal, J. and Gray, A. M. and Holman, R. R. and Clarke, P. M.},
  title   = {{UKPDS} Outcomes Model 2: A New Version of a Model to Simulate Lifetime
             Health Outcomes of Patients with Type 2 Diabetes Mellitus Using Data from
             the 30 Year {United Kingdom} Prospective Diabetes Study: {UKPDS} 82},
  journal = {Diabetologia},
  volume  = {56},
  number  = {9},
  pages   = {1925--1933},
  year    = {2013},
  doi     = {10.1007/s00125-013-2940-y},
  note    = {PMID: 23793713}
}

@article{ready2023checkmate817,
  author  = {Ready, Neal E. and Audigier-Valette, Clarisse and Goldman, Jonathan W. and
             Felip, Enriqueta and Ciuleanu, Tudor-Eliade and
             Garc{\'\i}a Campelo, Mar{\'\i}a Rosario and Jao, Kevin and
             Barlesi, Fabrice and Bordenave, St{\'e}phanie and Rijavec, Erika and
             Urban, Laszlo and Aucoin, Jean-S{\'e}bastien and Zannori, Cristina and
             Vermaelen, Karim and Ar{\'e}n Frontera, Osvaldo and
             Curioni Fontecedro, Alessandra and S{\'a}nchez-Gastaldo, Amparo and
             Juan-Vidal, Oscar and Linardou, Helena and Poddubskaya, Elena and
             Spigel, David R. and Ahmed, Samreen and Maio, Michele and Li, Sunney and
             Chang, Han and Fiore, Joseph and Acevedo, Angelic and Paz-Ares, Luis},
  title   = {First-Line Nivolumab plus Ipilimumab for Metastatic Non-Small Cell Lung
             Cancer, Including Patients with {ECOG} Performance Status 2 and Other
             Special Populations: {CheckMate} 817},
  journal = {Journal for ImmunoTherapy of Cancer},
  volume  = {11},
  number  = {2},
  year    = {2023},
  doi     = {10.1136/jitc-2022-006127},
  note    = {PMID: 36725084}
}

@article{andersen1982cox,
  author    = {Andersen, P. K. and Gill, R. D.},
  title     = {Cox's Regression Model for Counting Processes: A Large Sample Study},
  journal   = {The Annals of Statistics},
  year      = {1982},
  volume    = {10},
  number    = {4},
  pages     = {1100--1120},
}

@book{horn1985matrix,
  author    = {Horn, Roger A. and Johnson, Charles R.},
  title     = {Matrix Analysis},
  publisher = {Cambridge University Press},
  year      = {1985},
}

\end{document}